\documentclass[twoside]{article}

\usepackage{bm}

\usepackage{algorithm}
\usepackage{algpseudocode}
\usepackage{amsmath}
\usepackage{amssymb}        
\usepackage{amsfonts}       
\usepackage{amsthm}         
\usepackage{mathtools}      
\usepackage[utf8]{inputenc} 
\usepackage[T1]{fontenc}    
\usepackage{hyperref}       
\usepackage{url}            
\usepackage{booktabs}       
\usepackage{nicefrac}       
\usepackage{microtype}      
\usepackage{xcolor}         
\usepackage{cleveref}       
\makeatletter\providecommand{\theHALG@line}{}\renewcommand{\theHALG@line}{\arabic{algorithm}.\arabic{ALG@line}}\makeatother 

\usepackage{float}   

\theoremstyle{plain}
\newtheorem{theorem}{Theorem}[section]
\newtheorem{lemma}[theorem]{Lemma}
\newtheorem{corollary}[theorem]{Corollary}

\theoremstyle{definition}
\newtheorem{definition}[theorem]{Definition}
\theoremstyle{remark}

\usepackage[preprint]{aistats2027}
\begin{document}

%
\runningtitle{I use this title instead because the last one was very long}

%
%
\twocolumn[

\aistatstitle{Sharpness-Regularized Gradient Descent: A Framework that Explicitly Promotes Flatness --- at No Additional Cost}

\aistatsauthor{ Nadav Eisen \And Yuval Dagan  }

\aistatsaddress{ nadaveisen1@mail.tau.ac.il \And ydagan@tauex.tau.ac.il } 
]

\begin{abstract}
We develop a framework for non-convex optimization that biases the training algorithm to converge to \emph{wide} local minima: minima that are stable to small perturbations of the network parameters. Sharpness (and its opposite notion, wideness) is one of the most studied geometric properties of local minima in non-convex optimization, and has been linked to generalization, robustness to parameter noise, quantization and compression, weight averaging and stability under finetuning. Our algorithm regularizes the training with a term that promotes lower curvature. Interestingly, this term can be viewed as a heavy-ball momentum on the differences of consecutive gradients---that is a first-order proxy to a second-order derivative. Compared to the method of \emph{Sharpness Aware Minimization (SAM)}, which popularized sharpness-aware training and its variants that followed, this paper proposes a different algorithmic approach. It has the following advantages: (1) Our algorithm is provably locally stable only at wide minima, even with a small step size. In comparison, SAM will only escape sharp minima with a large step size, in an unstable way, the same way as SGD does. (2) Our algorithm essentially incurs no computational overhead, whereas most SAM-based approaches either introduce inefficiency or instability. (3) Our algorithm is a discretization of a new continuous optimization process which avoids sharp minima, the first of its kind to do so. (4) We provide an improvement with respect to the baseline SGD in CIFAR10/100 on different model architectures.
\end{abstract}

\section{Introduction}

The geometry of local minima plays a central role in non-convex optimization for deep learning. 
Among the most studied geometric properties is \emph{sharpness}, or equivalently its opposite notion of \emph{wideness}: a minimum is wide if the loss remains small under small perturbations of the network parameters. 
This stability property is important not only for generalization, but also for robustness to parameter noise and numerical perturbations, tolerance to quantization and compression, the effectiveness of weight-averaging methods, and stability under fine-tuning and more \cite{hochreiter1997flat,keskar2017large,dziugaite2017computing,dinh2017sharp,neyshabur2017exploring,foret2020sharpness,na2022trainflat,izmailov2018swa,wortsman2022modelsoups,bahri2022sam}. 
Consequently, a major goal in modern training algorithms is to bias optimization toward wide minima rather than merely toward minima with low empirical loss.

Sharpness of local minima has significantly come into attention following the paper \cite{foret2020sharpness}, which strives to minimize the sharpness of the learned optima, while reducing the test error and improving generalization in standard benchmarks. Their method is based on the framework of \emph{perturbed loss minimization}. Concretely, let $w$ denote the model weights and $L(w)$ be the loss at $w$. Their method, Sharpness Aware Minimization (SAM) strives to optimize a sharpness proxy which considers the maximum loss in a neighborhood of $w$, defined as $L'(w) :=\max_{w'\colon \|w'-w\|\le \epsilon} L(w')$. In order to approximately optimize this loss, it takes two gradient steps per iteration, including an ascent step that aims at finding an approximate maximizer of the loss in the neighborhood of the current iterate.

Theoretically, the proxy loss analyzed by SAM and its follow-up papers does not guarantee an escape from a sharp minima. In fact, \emph{the proxy loss preserves the sharp local minima of the original loss}, assuming that there is no point with better loss in a small neighborhood. For example, consider the simple function $L(w) = \lambda\|w\|_2^2$. It has a local (and a global) minima at $0$. The minima becomes sharper as $\lambda$ increases. However, regardless of $\lambda$, the proxy loss $L'(x) = \lambda (\|w\|+\epsilon)^2$ will always have a local minima at $0$.  The same phenomena holds essentially at any local minima. Hence, minimizing the proxy loss is not intrinsically biased away from sharp minima; when SAM does avoid them, this is an artifact of its discrete dynamics (its step size and perturbation radius), under which it oscillates around sharp minima \cite{bartlett2023dynamics}.

While SAM attained improved gains in the test error, its downside is the need to take an extra gradient step in each round, which results in a \emph{double computational cost}. Various variants of SAM were suggested to reduce this overhead, however,  each of them suffers from one of the following limitations: a time overhead, a memory overhead, or an oversensitivity to the regularization parameters of this method (as discussed in the related work section). 

Other sharpness-aware methods were developed which broke the mold of SAM's perturbed-loss minimization framework. The most similar of these methods to our proposed SRGD is ALTO \cite{zhao2026exploring}. SRGD may be seen as a "coarse" tuning of ALTO, with momentum term $\beta_1$ set to 0. In addition, SRGD based on SGD instead of Lamb and includes a slight practical modification (described in \ref{sec:experiments}).


\subsection{Our Contribution}
This paper suggests a method that \emph{provably converges only to wide local minima}. Further, it achieves this with \emph{almost no computational overhead}. The idea is to add a regularization term that penalizes sharp minima. Concretely, it approximates a directional second derivative of the function using the last two iterations, via a Taylor approximation. This estimate is then used as a regularization term. Although this method makes coarse estimations in order to avoid a computational overhead, we prove that it promotes flatness. Experimentally, we show that it improves over the baseline SGD without incurring computational overhead. We summarize our contributions below:
\begin{itemize}
    \item We propose a method similar to ALTO \cite{zhao2026exploring} that converges only at wide local minima, whereas SAM's proxy loss does not erase sharp minima and is prone to converging there.
    \item The algorithm is simple: it adds a heavy-ball momentum on differences of consecutive gradients.
    \item The method incurs no computational overhead.
    \item We provide theoretical guarantees, ensuring that our method does not converge to sharp minima or to saddle points. Moreover, we prove convergence to a wide minima in the convex case.
    \item We show validation performance improvements over the baseline SGD on CIFAR-10/100 and ImageNet-32 with different model architectures.
\end{itemize}

And, most eminently, we prove that SRGD \emph{has the following novel properties, the first two of which have never been proven for any sharpness-aware optimization method}:
\begin{itemize}
    \item The algorithm has unstable and non-cyclic behavior around sharp minima, escaping without oscillating back and forth, even in the continuous limit when the step size approaches zero. These properties are not attained by neither SAM nor SGD.
    \item The algorithm is derived from a continuous flow which also provably escapes sharp minima, the first continuous model of an optimization algorithm developed to do so.
    \item The algorithm reduces empirical sharpness through the decrease of the largest estimated eigenvalue of the hessian of the loss function at convergence over the baseline SGD; we find that SRGD reduces sharpness drastically while improving or retaining performance.
\end{itemize}

\section{Prior Work}

Many notations exist for the measure of sharpness of a point $w\in P \subset\mathbb{R}^n$  on the domain of a training loss function $L_S:P\rightarrow \mathbb{R}$ \cite{foret2020sharpness,wen2022does,kalra2026scalable}, but what they all attempt to capture is the curvature of the loss function, i.e., its second-order sensitivity to minor model weight changes.
The connection between the sharpness of the objective loss function and generalization of the model trained on it has been studied extensively.  \cite{keskar2017large} were one of the first to show a significant empirical connection between sharpness and generalization in modern DNNs. Theoretical connections between varied definitions of sharpness and generalization have been observed as well \cite{haddouche2024pac,dziugaite2017computing}. However, while sharpness-aware methods have been shown experimentally to improve generalization \cite{foret2020sharpness}, the connection between sharpness itself and generalization has come into question \cite{dinh2017sharp,andriushchenko2023modern,schliserman2025flat}.
\subsection{Sharpness Aware Minimization}
Most new sharpness-aware training methods fall under one main framework: perturbed loss minimization.  These variants attempt to find a constant-radius region with a minimal maximal admitted loss value within them. Given a training loss function $L_S$ and a perturbation radius $\rho>0$, they replace $L_S$  with a perturbed loss $L_p$ which they minimize instead, yielding the following minimization objective:
 \[
\min_{w\in P}(L_p(w)) :=
\min_{w\in P} \max_{||v||<\rho}L_S(w+v)
\]
given some perturbation radius $\rho$.
The first perturbed loss minimizer proposed was \emph{Sharpness Aware Minimization (SAM)} \cite{foret2020sharpness}, which uses two gradient samples per step to estimate the gradient of the perturbed loss function $L_p(x)$. 
 \begin{align*}
w_{t+1}&=w_t-\eta \cdot \nabla L_S\left( w_t+\rho\cdot \frac{\nabla L_S(w)}{||\nabla L_S(w)||}\right)\\&\approx w_t-\eta\cdot\nabla L_p(w) 
\end{align*}
\subsection{Variants of SAM}
Many variants of this novel method soon followed, all inspired from the same perturbed loss minimization goal. 

Some of these new variants have attempted to eliminate the extra gradient sampling step entirely. 
\begin{itemize}
    \item \cite{ji2024single} replaced the gradient sampled for the perturbation ascent step with the gradient sampled in the previous descent step, and showed success in improving generalization limited to sparse DNNs.
    \item Momentum-SAM \cite{becker2024momentum} uses the negative direction of the accumulated momentum vector for a perturbation, and is the most similar method to the one we propose in terms of computational cost, being essentially zero. While not claiming to improve upon SAM in any setting on a per-epoch basis, Momentum-SAM does still deliver remarkable improvements over the base optimizer. However, it is still sensitive to tuning its parameters which can yield instability and overhead in parameter tuning (see discussion below).
\end{itemize}   

Other perturbed loss minimizers opted to keep the extra gradient step, but compute it more efficiently. 
\begin{itemize}
    \item Efficient Sharpness Aware minimization \cite{du2021efficient}, chooses to base the ascent-step perturbation only on either a random set of model weights or a set of high-loss data points of the batch, while not computing  any other gradient components for the ascent step. This method still comes at a high 40-60pp additional computational cost to the base optimizer, but performs remarkably well in experiments.
    \item Sparse-SAM \cite{mi2022make} operates on a similar principle by using a binary mask on the parameters to perturb only some of the model weights obtained from either Fischer Information or dynamic sparse training, and still comes at a high 50pp to the base optimizers computational cost while retaining the same performance as SAM.
    \item Sharpness Aware Minimization Parallelized (SAMPa) \cite{xie2024sampa} allows the perturbation ascent step and the gradient descent step to be computed in parallel, and as such can be computed at potentially the same amount of runtime as the base optimizer given enough parallel compute, while outperforming SAM.
\end{itemize}

Almost all perturbed loss minimization methods share the common disadvantage of sensitivity to the $\rho$ parameter -  the magnitude of the perturbation -  which is especially detrimental given that the optimal $\rho$ is dependent on the parameterization of the loss function and base optimizer hyperparameters. This possibly yields instability and a high cost at parameter tuning. Adaptive Sharpness Aware Minimization \cite{kwon2021asam} is one of the only perturbed loss minimizers that compensates for this problem effectively, but still comes at double the computational cost to the base optimizer that almost all other perturbed loss minimization methods incur.

Another critical weakness of the perturbed loss minimization framework, first proposed by \cite{zhuang2022surrogate}, is that a solution reached by SAM is not guaranteed to be flat. They atoned for this weakness by introducing another gradient ascent step after the full perturbed loss step, aimed at reducing a term they defined as the surrogate gap (which is more or less equivalent to sharpness) at a direction orthogonal to the perturbed-loss step. This method showed significant empirical performance improvements and attractive theoretical properties, but still made no improvements of computational cost.


\subsection{Other Sharpness-Aware Methods}
New research has explored methods to train DNNs while biasing their parameter weights towards flat minima of their objective loss function; these new methods were developed with the same motivation as SAM while not following the same perturbed loss minimization framework (and as such cannot be seen squarely as "variants" of SAM). As a result, many of the aforementioned disadvantages of SAM are completely rectified.

Sharpness Aware Training for Free \cite{du2022sharpness} introduced a novel trajectory loss based on the KL-divergence between the outputs of DNNs with the current weights and past weights to estimate a perturbed-gradient step. This variant showed immensely promising experimental results. However, computing its trajectory loss required either significant memory overhead when scaled with the size of the training dataset or an extra forward pass.

In addition, \cite{zhao2022penalizing} demonstrated theoretically that normalized GD and GD on the objective $\sqrt{L_S}$ (where $L_S$ marks empirical loss) are biased towards flat minima independent of learning rate, as opposed to GD's sharpness avoidance, which is dependent entirely on the learning rate (as shown by \cite{cohen2021gradient} as well as our own theoretical results). They provided limited experimental results on DNNs to justify their claim.

The most similar of these new, unique methods to the method we developed is ALTO by \cite{zhao2026exploring}. This method was developed simultaneously and independently of SRGD (which we will introduce shortly) and draws from the same intuitive principle for its update rule: introducing a "gradient momentum" term which biases the iterates towards flat minima. The authors motivated their new optimization method as descent on the term $\|\nabla L_S\|^2$ - shown by \cite{zhao2022penalizing} to penalize sharpness - while we motivated SRGD as minimizing a different term - which also penalizes sharpness. 

As such, our most important novelties in this paper in relation to the current research landscape are provable sharpness avoidance properties - both in the discrete and continuous formulations of SRGD - as well as strong empirical verification the sharpness reduction property of SRGD; all of these properties are manifest in a practical no-overhead optimization method: SRGD.

\section{Sharpness Regularized Gradient Descent}

\subsection{The Update Rule}

We outline the definition and formulation of our novel optimization method, Sharpness Regularized Gradient Descent (SRGD). The update step of our new optimizer is as follows:
\begin{equation}
\label{eq:update-rule}
\begin{split}
        w_{t+1}=w_t-\eta\cdot\nabla L_S(w_t)+\beta\cdot(w_t-w_{t-1})
    \\
    +\bm{\zeta\cdot(\nabla L_S(w_t)-\nabla L_S(w_{t-1}))}
\end{split}
\end{equation}

where $\eta,\zeta,\beta$ are scaling constants. The full pseudocode for the algorithm is in Algorithm~\ref{alg:cc_momentum}.

\begin{algorithm}[H]
\caption{Sharpness Regularized Gradient Descent}
\label{alg:cc_momentum}
\begin{algorithmic}[1]
    \State {\bfseries Input:} Initial weights $w_0, w_1$ with $w_1 = w_0 - \eta\, \nabla L_S(w_0)$, learning rate $\eta$, overdamping factor $\zeta$, momentum $\beta$,
    \State {\bfseries Input:} Loss function $L_S$, Gradient $\nabla L_S$
    \For{$t = 1$ {\bfseries to} $T$}
        \State $g_t \gets \nabla L_S(w_t)$ \Comment{Compute current gradient}
        \State $\Delta w_t \gets w_t - w_{t-1}$ \Comment{Compute displacement}
        \State $\Delta g_t \gets g_t - g_{t-1}$ \Comment{Gradient of Bregman Divergence}
        \State $w_{t+1} \gets w_t - \eta \cdot g_t +\zeta \cdot \Delta g_t+ \beta \cdot\Delta w_t$ \Comment{Final update}
    \EndFor
    \State {\bfseries Output:} Final weights $w_{T+1}$
\end{algorithmic}
\end{algorithm}

Marking $t_{grad},s_{grad}$ the total time/space complexity of sampling/storing one loss gradient w.r.t. the model parameters: note that the base heavy-ball momentum SGD requires $T$ samples to the gradient oracle, and $O(T\cdot t_{grad})$ time complexity in total, to which SRGD adds no additional gradient samples, and also runs in $O(T\cdot t_{grad})$ time. In addition, heavy-ball momentum SGD requires storing 2 vectors in model/gradient space - one for the sampled gradient and another for the iterate momentum; SRGD adds only one additional stored model/gradient space vector, the "gradient momentum". As such, both methods attain $O(s_{grad})$ space complexity. We verify our claim of minimal time/space overhead in section \ref{sec:experiments}.
 
\cite{wen2022does} showed that worst-direction sharpness being decreased is not implied by the perturbed loss minimization objective, and rather is an implicit property of the optimizer itself. Critically, we seek to develop an optimizer that minimizes sharpness \emph{explicitly}. For this, we develop a sharpness-dependent regularization term which we minimize alongside the empirical loss. We also show that the continuous field our optimization update rule models avoids sharp minima, implying that our optimization method avoids sharp minima \emph{explicitly}.

\subsection{Intuitive Relation to Other Optimization Methods}

At a glance,  the update rule \ref{eq:update-rule} simply adds a heavy-ball "gradient momentum" term manifest in the difference between the gradient in the current iterate and the last, $g_t-g_{t-1}$. We observe how this "gradient momentum" helps generate instability even when modeled on a continuous flow in \ref{app:continuous}. 

\begin{figure}[H]
  \centering
  \includegraphics[width=\columnwidth]{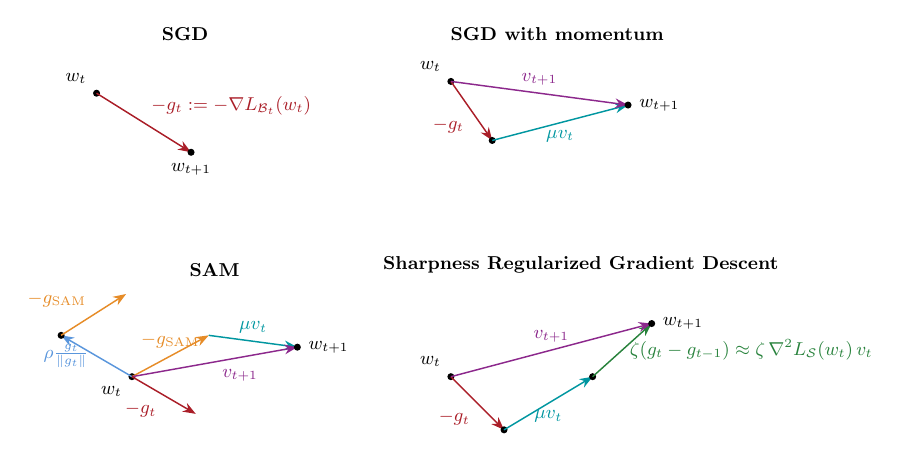}
  \caption{Schematic comparison of SRGD Updates compared with other optimizers. $w_t$ mark the iterates of the optimizers, $g_t$ marks the observed gradient of the objective function at each iterate, $v_t:=w_t-w_{t-1}$ , and $g_{SAM}:=\nabla L_S(w_t+\rho\frac{g_t}{\|g_t\|})$}
  \label{fig:optimizers}
\end{figure}

In addition, our algorithm can be thought of as a conjugate opposite of optimistic gradient descent:
\begin{equation}
w_{t+1}=w_t-\eta\cdot\nabla L_S(w_t)-\eta\cdot(\nabla L_S(w_t)-\nabla L_S(w_{t-1}))
\end{equation}
Optimistic gradient uses the term $\nabla L_S(w_t)-\nabla L_S(w_{t-1})$  for curvature awareness to guide the iterates to better convergence rates. SRGD completely reverses this logic, and instead uses curvature awareness to guide the iterates \emph{away from minima at a rate proportional to their curvature magnitude}.
Figure~\ref{fig:optimizers} contains an illustration, comparing SGRD to other optimization methods.

\subsection{Motivation for the Regularization Term}

Wide minima are ones whose Hessian's spectral norm is bounded. 
Minimizing this norm naively is a very computationally expensive task, since it's a $d\times d$ matrix where $d$ is the number of parameters, that can be very large in DNNs. Throughout this section, we show how to make various simplifications, to remove the computational overhead almost completely. Later, we prove that in spite of these simplifications, our algorithm incentivizes the training dynamics to converge exactly to non-sharp local minima, namely, to those local minima $w^*$ whose sharpness measure $\|\nabla^2 L_S(w^*)\|$ is lower than a threshold that can be adjusted by selecting the hyperparameters of our method appropriately. Empirically, we observe that our method's sharpness-minimization properties are indeed sensitive to changes in the parameters that define this threshold.

The first challenge is a computational difficulty of calculating the Hessian of the loss. It is a matrix with $d\times d$ entries, where $d$ is the dimensionality of the weights of a DNN, which often contains millions, billions, and (recently) even trillions of parameters. \cite{fedus2022switch}.

Towards saving computation, we first describe an equivalent formulation of the spectral norm of the Hessian, evaluated at some reference point $w=\xi$:
\[
\|\nabla^2L_S(\xi)\| = \max_{v \in \mathbb{R}^d \colon \|v\|=1} \left| \frac{\partial^2 L_S(\xi)}{\partial v^2}\right| 
\]
where a directional second derivative in the direction of $v$ just corresponds to the second derivative of the function $f_{\xi,v}(r) = L_s(\xi+rv)$. For a local minima $\xi=w^*$ this absolute value can be omitted, since $f_{w^*,v}$ must be greater or equal to $0$ and we will omit the absolute value completely.

To save computation, we compute the second derivative just at a single direction $v$. To do so, we first Taylor approximate $f_{\xi,v}$ as a function of $r$, yielding:
\[
f_{\xi,v}(r) = f_{\xi,v}(0) + r f_{\xi,v}'(0) + \frac{r^2}{2} f_{\xi,v}''(0) + O(r^3),
\]
where $f_{\xi,v}'$ and $f_{\xi,v}''$ denote derivatives of $f_{w,v}$ with respect to $r$. If we omit the third order error term, we can extract the second derivative by
\begin{equation} \label{eq:der2-aprx}
f_{\xi,v}''(0) \approx \frac{2}{r^2} \left(f_{\xi,v}(r) - f_{\xi,v}(0) - r f_{\xi,v}'(0) \right)
\end{equation}
Now, let us fix the center $\xi$ of the Taylor expansion. For any $w$, we can use Eq.~\eqref{eq:der2-aprx} to approximate the second derivative of the loss in the direction $v_w = (w-\xi)/\|w-\xi\|$. Substituting $L_S$ back instead of $f_{\xi,v_w}$ and substituting , $r =r_w:= \|w-\xi\|$, we obtain:
\[
v_w^\top \nabla^2 L_S(\xi) v_w \approx R_\xi(w),
\]
where
\[
R_\xi(w)= 2\frac{L_S(w)-L_S(\xi)-\langle w-\xi,\nabla L_S(\xi)\rangle}{r_w^2}
\]
We would like to minimize $R_\xi(w)$, which is an estimate of a second derivative. Therefore, we would have liked to add $R_\xi(w)$ as a regularizer to our loss function. However, due to the term $r_w^2 = \|\xi-w\|^2$ in the denominator, the term $R_\xi(w)$ becomes unstable for $\xi\approx w$. 

Instead, we wish to add a smooth, adversarial regularization term to our objective that would help escape sharp minima. Such a term is realized in the form:
\[
\begin{split}
    -D_{L_S}(w,w^*)
    =
    -L_S(w)+L_S(w^*)+
    \\\langle w-w^*,\nabla L_S(w^*)\rangle
    =
    -\frac{1}{2}r_w^2\cdot R_\xi(w)
\end{split}
\]
By seeking to minimize a term that is the product of $-\frac{1}{2}r_w^2$, the distance squared between our current point and the previous reference point, and $R_\xi(w)$, our measure of the sharpness of the loss landscape, we seek to maximize the distance between the current point and the previous point, at a rate proportional to the directional sharpness measured at the previous point. As such, by minimizing the term, we tend to escape sharp minima.
We may obtain the gradient by $w$:
\[
\nabla_w(-D_{L_S}(w,w^*))
=\nabla L_S(w^*)-\nabla L_S(w)
\]

Our new update rule becomes:
\[
\begin{split}
    w_{t+1}=w_t-\nabla_{w_t}(\eta\cdot
L_S(w_t))
\\-(\nabla_{w_t}(-\zeta\cdot D_{L_S}(w_t,w_{t-1})))
+\beta\cdot(w_t-w_{t-1})
\end{split}
\]
\[
\begin{split}
    =w_t-\eta\cdot\nabla L_S(w_t)+\beta\cdot(w_t-w_{t-1})
\\
+\zeta\cdot(\nabla L_S(w_t)-\nabla L_S(w_{t-1}))
\end{split}
\]
Where $\zeta,\eta$ are scaling coefficients for our two objectives, the loss value and directional loss sharpness, and $\beta$ controls the momentum added from past iterates.

\subsection{Continuous Derivation: Explicit Bias Toward Flat Minima}
\label{app:continuous}

To prove that our method is \emph{explicitly} biased towards flat minima, we show that it is derived from a continuous process which, as opposed to gradient flow, avoids sharp minima.

Our method may also be derived as a discretization of the following ODE:
\begin{equation}
\label{eq:pde}
    \ddot{w}=(\delta\cdot \nabla ^2L_S(w) - \gamma\cdot I)\cdot\dot{w}
-\xi\cdot\nabla L_S(w)
\end{equation}
Which is analogous to the continuous momentum method, but with a twist, As with regular momentum,  $\ddot{w}$  is dependent on $-\gamma\dot{w}$, as to create a "damping" effect which reduces velocity and leads to convergence. However, in our new continuous process, we add a new additional term $\delta\cdot \nabla ^2L_S(w) \dot{w}$ to the equation of $\ddot{w}$ as to create the opposite effect: to negate and eventually flip the effect of the "damping" term when $\delta\cdot \nabla ^2L_S(w)$ is large enough. Instead of damping the system and leading to convergence, on the contrary the addition of this new term leads to (provable) instability.
 If $\delta\cdot \nabla ^2L_S(w) - \gamma\cdot I\prec0$, then the system is damped and loses velocity over time, converging towards a certain point $w$ if the inequality continues to stay true.  If $\delta\cdot \nabla ^2L_S(w) - \gamma\cdot I\succ0$ however, the system gains an exponential amount of velocity over time, becoming unstable. The operator $\delta\cdot \nabla ^2L_S(w) - \gamma\cdot I$  creates an "edge of stability" dependent the model-space loss curvature over which the system converges or diverges, the first of its kind for any continuous loss minimization flow model in ML. 

Our discrete formulation \ref{eq:update-rule} acts as a discrete approximation of this system, as if we define $\eta=\xi s,\beta=1-\gamma\sqrt{s},\zeta=\delta\sqrt{s}$ , we can reformulate the update rule as:

\[
w_{t+1}=w_t+\sqrt{s}\cdot m_t
\]
\[
\begin{split}
    m_{t+1}= m_t-\gamma\sqrt{s}\cdot m_t- \xi\sqrt{s}\cdot\nabla L_S(w_t)
    \\+
\delta\cdot(\nabla L_S(w_t)-\nabla L_S(w_{t-1}))
\end{split}
\]
If we assume a bound $L_3$ on the third order derivative of $L_S$, we can further expand: 
\[
\begin{split}
    m_{t+1}=(1-\gamma\sqrt{s})\cdot m_t- \xi\sqrt{s}\cdot\nabla L_S(w_t)
    \\+
\delta\sqrt{s}\cdot(\nabla^2L_S(w_t)\cdot m_t+O(L_3\cdot\sqrt{s}\cdot \|m_t\|^2))
\end{split}
\]
Dividing by $\sqrt{s}$ and taking $s\rightarrow0$, we obtain $\dot m = -\gamma\, m -\xi \nabla L_S(w) + \delta\,\nabla^2L_S(w)\, m$, which combined with $\dot w = m$ yields the ODE \eqref{eq:pde}.

\section{Results}

We outline below the theoretical guarantees of SRGD in relation to wide minima and objective function convergence. 

First, we show nonconvex stationarity - the vanishing of the gradient norms averaged over the iterates at a rate identical to gradient descent with heavy-ball momentum.

\begin{theorem}[Nonconvex Stationarity - Informal]
For $L_2$-smooth and $L_1$-Lipschitz empirical loss $L_S$ with bounded measured noisy gradients, for $\eta,\zeta=\Theta\!\left(\frac{1}{\sqrt{T}}\right)$,  the auxiliary momentum iterates $(y_t)_{t=1}^{T}$ of SRGD converge to a stationary point at rate:
\[
\mathbb{E}\left[\frac{1}{T}\sum_{t=1}^T||\nabla L_S(y_t)||^2\right] = O\left(\frac{1}{\sqrt{T}}\right)
\]
\end{theorem}

As well as convergence to the global minima of a smooth convex empirical loss function, also at a rate identical to gradient descent with heavy-ball momentum.

\begin{theorem}[Convex Convergence - Informal]
For $L_2$-smooth and $L_1$-Lipschitz empirical loss $L_S$ with bounded measured noisy gradients, for $\eta,\zeta=\Theta\!\left(\frac{1}{\sqrt{T}}\right)$, marking $L^*$ the global minimum of the empirical loss function, the auxiliary momentum iterates $(y_t)_{t=1}^{T}$ of SRGD satisfy:
\[
L_S(\frac{1}{T}\sum_{t=1}^Ty_t)-L^*\leq O(\frac{1}{\sqrt{T}})
\]
\end{theorem}

We also analyze which $\lambda$-wide minima \ref{def:wide-minima} the algorithm converges to:

\begin{theorem}[Discrete Iterates Sharpness Convergence - Informal]
  The iterates of SRGD either converge to a $\min\!\left\{\frac{1-\beta}{\zeta},\;\frac{2(1+\beta)}{\eta-2\zeta}\right\}$-wide minimum \ref{def:wide-minima} or are locally unstable, when $\frac{\zeta}{\eta}<\frac{1}{2}$; and converge to a $\frac{1-\beta}{\zeta}$-wide minimum or are locally unstable otherwise.
    \end{theorem}

Notice that we cannot guarantee that the algorithm always converges. Indeed, if there is no wide minima, the algorithm is not going to converge, since it doesn't converge to any other point. Further, even if there is a wide minima, there is no guarantee that any gradient-based method may find it under a reasonable constraint of computation budget. All in all, for any gradient-based method, convergence is still an artifact of the sharpness of the loss function itself.

We also analyze the behavior of our discrete method while infinitesimally close to local minima and find that for large enough $\zeta$ there are three phases in the convergence, depending on how wide the minimum is:

\begin{itemize}
    \item Wide minima: local convergence
    \item Moderately sharp minima: stable cyclic divergence
    \item Very sharp minima: non-stable, non-cyclic divergence
\end{itemize}

\begin{theorem}[Stable Updates - Informal]
    Around any sharp local minimum $w^\star$ with $\lambda_{\max}(\nabla^2 L_S(w^\star)) > b_{\mathrm{hb}}(\eta,\zeta,\beta)$ (see formal version for definition of $b_{hb}$), the linearized SRGD iteration is locally unstable, and the iterates generically escape a neighborhood of $w^\star$. The character of this escape is either oscillatory, rotational (on a lifted state which includes the last two iterates of the algorithm), or mono-directional. If $\zeta\geq\eta/2$, we can completely do away with oscillatory escape from sharp minima; in particular, for $\eta/2\leq\zeta\leq\eta$, tunings which also satisfy the parameter conditions of our convergence results, the escape is rotational. See  \ref{cor:stability} for exact behavior dependent on $\zeta$ and $\nabla^2 L_S(w^\star)$.
\end{theorem}

\begin{figure}[H]
  \centering
  \includegraphics[width=\columnwidth]{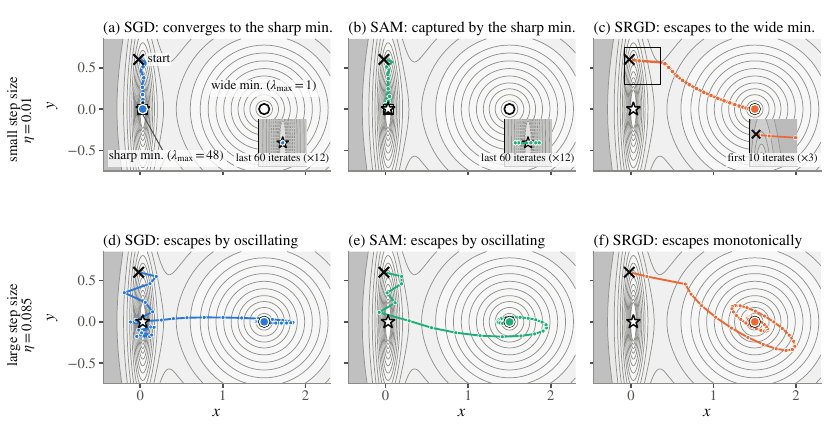}
  \caption{Convergence dynamics for different gradient methods on a loss function on $\mathbb{R}^2$. The top three figures demonstrate that even with a low learning rate, SRGD diverges from sharp minima while SGD and SAM converge. The bottom three figures demonstrate that even when SGD and SAM escape sharp minima (due to a higher learning rate tuning), they do so in an oscillatory manner, while SRGD diverges without oscillating.}
\end{figure}

Note that elementary gradient-based methods only escape sharp minima through oscillatory divergence  \cite{cohen2021gradient}, and in stark contrast, our method (potentially) escapes through mono-directional divergence, similar to how gradient-based methods escape saddle points.

Lastly we show that the continuous system which our discrete system approximates also escapes sharp local minima:

\begin{theorem}[Sharpness Avoidance in the Continuous Case - Informal]
  The SRGD continuous ODE \ref{eq:pde}   locally converges to a $\frac{\gamma}{\delta}$ wide minima, and is locally unstable for other minima.  Gradient flow w/momentum converges to a minima no matter how sharp.
\end{theorem}

\begin{figure}[H]
  \centering
  \includegraphics[width=\columnwidth]{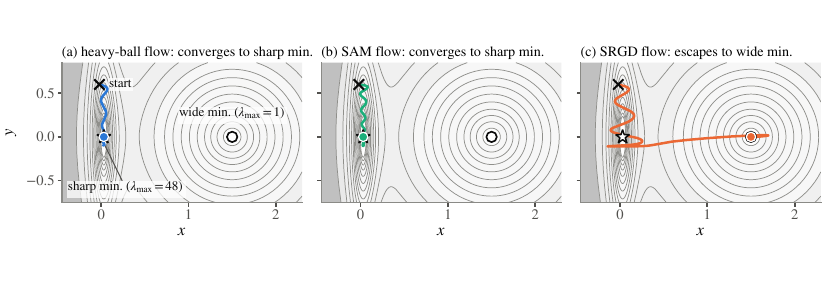}
  \caption{Simulated dynamics of the continuous versions of gradient methods on a loss function on $\mathbb{R}^2$. Figures (a), (b) and (c) correspond to heavy-ball momentum SGD flow, SAM flow, and SRGD flow respectively. SGD and SAM remain locally stable and converge to the sharp minimum, while SRGD diverges and eventually reaches the wide minimum.}
\end{figure}

As noted, \cite{wen2022does} demonstrated that the SAM objective is not explicitly biased towards flat minima, while we show that ours provably is.

\section{Experiments}
\label{sec:experiments}
We run a slightly modified version of SRGD in practice:
\begin{equation}
\begin{aligned}
w_{t+1} = w_t &- \eta\,\nabla L_S(w_t) + \beta\,(w_t - w_{t-1}) \\
&+ \mathbf{1}_{B_t > 0}\;\zeta\,\bigl(\nabla L_S(w_t) - \nabla L_S(w_{t-1})\bigr),
\end{aligned}
\end{equation}
where $B_t := \sum_{s=2}^{t} D_s$ and $D_t := L_S(w_t) - L_S(w_{t-1}) - \langle \nabla L_S(w_{t-1}),\, w_t - w_{t-1} \rangle$.
Only using gradient momentum if the accumulated Bregman divergence of the loss function between consecutive iterates is positive, as to escape locally convex minima with the same provable theoretical properties and not affect or potentially harm divergence behavior from saddle points and concave regions.

Throughout the tables below: we mark the best-epoch measured accuracy of the trained model on the validation set in pp as "Val. acc.", measured empirical sharpness - the (estimated) largest eigenvalue of the empirical loss by our definition - as "Sharpness", and total wall-clock time per-epoch throughput compared to the base optimizer (SGD) as Thr. Hyperparameter and training settings are described in appendix section \ref{sec:hyperparameters}.

Our first experiments use ResNet-56 \cite{he2016deep} and VGG-16-BN \cite{simonyan2014very} on CIFAR-10/100 \cite{krizhevsky2009learning} (Table~\ref{tab:results-cifar}).

\begin{table}[H]
\centering
\setlength{\belowcaptionskip}{4pt}
\caption{Top-1 validation accuracy (\%) on CIFAR-10/100 for ResNet-56 \cite{he2016deep} and VGG-16-BN \cite{simonyan2014very}; mean $\pm$ std over 4 seeds.}
\label{tab:results-cifar}
\small
\setlength{\tabcolsep}{5pt}
\begin{tabular}{lcc}
\toprule
\textbf{Optimizer} & \textbf{ResNet-56} & \textbf{VGG-16-BN} \\
\midrule
\multicolumn{3}{l}{\textit{CIFAR-10}} \\
SGD      & 92.45 ± 0.69 & 93.79 ± 0.13 \\
SRGD     & 92.83 ± 0.54 & 93.89 ± 0.05 \\
SAM      & 93.20 ± 0.21 & 94.58 ± 0.10 \\
HALF-SAM & 90.69 ± 1.78 & 93.88 ± 0.12 \\
\midrule
\multicolumn{3}{l}{\textit{CIFAR-100}} \\
SGD      & 68.32 ± 0.81 & 73.98 ± 0.29 \\
SRGD     & 68.86 ± 0.71 & 74.27 ± 0.02 \\
SAM      & 69.92 ± 0.92 & 75.20 ± 0.23 \\
HALF-SAM & 66.34 ± 2.44 & 73.59 ± 0.15 \\
\bottomrule
\end{tabular}
\end{table}

We then compare SGD and SRGD against other low-overhead sharpness-aware methods on CIFAR-10/100 with WRN-28-10 \cite{zagoruyko2016wide} (Table~\ref{tab:results-wrn}).

\begin{table}[!htb]
\centering
\setlength{\belowcaptionskip}{4pt}
\caption{Top-1 validation accuracy (\%), empirical sharpness and throughput relative to SGD on CIFAR-10/100 for WRN-28-10.}
\label{tab:results-wrn}
\small
\setlength{\tabcolsep}{3.5pt}
\begin{tabular}{lccc}
\toprule
\textbf{Optimizer} & \textbf{Val. acc.} & \textbf{Sharpness} & \textbf{Thr.} \\
\midrule
\multicolumn{4}{l}{\textit{CIFAR-10}} \\
SGD      & 95.53 ± 0.12 & 0.0877 ± 0.0265 & 1.00 \\
SRGD     & 95.75 ± 0.09 & 0.0562 ± 0.0218 & 1.00 \\
MESA     & 95.87 ± 0.09 & 0.0662 ± 0.0197 & 0.79 \\
MSAM     & 95.88 ± 0.02 & 0.0507 ± 0.0089 & 0.98 \\
SAM      & 95.97 ± 0.14 & 0.0157 ± 0.0051 & 0.51 \\
HALF-SAM & 95.21 ± 0.08 & 0.0472 ± 0.0051 & 1.02 \\
\midrule
\multicolumn{4}{l}{\textit{CIFAR-100}} \\
SGD      & 77.79 ± 0.19 & 0.1533 ± 0.0564 & 1.00 \\
SRGD     & 78.31 ± 0.28 & 0.0380 ± 0.0050 & 0.98 \\
MESA     & 78.23 ± 0.23 & 0.0947 ± 0.0097 & 0.78 \\
MSAM     & 77.97 ± 0.40 & 0.0562 ± 0.0151 & 0.96 \\
SAM      & 78.59 ± 0.12 & 0.0178 ± 0.0027 & 0.50 \\
HALF-SAM & 77.73 ± 0.29 & 0.0417 ± 0.0045 & 1.00 \\
\bottomrule
\end{tabular}
\end{table}

We repeat this experiment with VGG-16-BN on Imagenet-32 (Table~\ref{tab:results-imagenet-vgg}).

\begin{table}[H]
\centering
\setlength{\belowcaptionskip}{4pt}
\caption{Top-1 validation accuracy (\%), empirical sharpness and throughput relative to SGD on Imagenet-32 for VGG-16-BN.}
\label{tab:results-imagenet-vgg}
\small
\setlength{\tabcolsep}{3.5pt}
\begin{tabular}{lccc}
\toprule
\textbf{Optimizer} & \textbf{Val. acc.} & \textbf{Sharpness} & \textbf{Thr.} \\
\midrule
SGD                   & 47.39 ± 0.04 & 8.0091 ± 0.5013 & 1.00 \\
SRGD ($\zeta{=}0.01$) & 47.47 ± 0.10 & 6.9495 ± 0.6682 & 0.97 \\
MESA                  & 48.40 ± 0.07 & 7.9324 ± 0.6343 & 0.63 \\
MSAM                  & 47.72 ± 0.07 & 4.4241 ± 0.2240 & 0.80 \\
SAM                   & 49.81 ± 0.08 & 5.4018 ± 0.5901 & 0.39 \\
\bottomrule
\end{tabular}
\end{table}

\begin{figure}[H]
\centering
\includegraphics[width=\columnwidth]{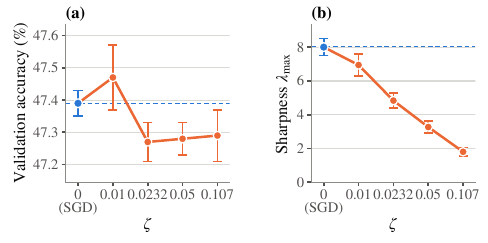}
\caption{SRGD with different $\zeta$ on VGG-16-BN / Imagenet-32: (a)~top-1 validation accuracy (\%) and (b)~empirical sharpness, mean $\pm$ std over seeds. The leftmost point and dashed line are SGD ($\zeta=0$).}
\label{fig:zeta-vgg}
\end{figure}

Sweeping $\zeta$ (Figure~\ref{fig:zeta-vgg}) reveals a tight relationship between SRGD's gradient-momentum parameter and measured sharpness, further supporting our theory, whereas the relationship between sharpness and validation accuracy is much looser: excessive flatness eventually yields diminishing returns in generalization.

We report the GPU memory overhead of SRGD over SGD in all our settings.

\begin{table}[H]
\centering
\setlength{\belowcaptionskip}{4pt}
\caption{GPU memory used (MB) by SGD and SRGD in our settings.}
\label{tab:memory}
\small
\begin{tabular}{lcc}
\toprule
\textbf{Model / Dataset} & \textbf{SGD} & \textbf{SRGD} \\
\midrule
WRN-28-10 / CIFAR-10     & 7537  & 7816  \\
WRN-28-10 / CIFAR-100    & 7538  & 7784  \\
VGG-16-BN / ImageNet-32  & 881.0 & 996.3 \\
ViT / ImageNet-32        & 2433  & 2485  \\
\bottomrule
\end{tabular}
\end{table}

\section{Limitations}

SRGD shows limited generalization performance in parts of our experiments. Although our experiments show that sharpness-aware methods improve generalization, existing literature argues (and we show) that the link between sharpness and generalization is less concrete than postulated.

\newpage
\subsection*{AI use statement}

In this work, we used generative AI tools for proof verification, assisting in writing/formatting proofs, formulating mathematical claims, and implementing/integrating methods in parts of the source code of our experiments. We have not used generative AI tools for generating synthetic datasets, helping develop theoretical models or conceptual frameworks, providing critical ingredients for proving mathematical claims, designing or providing feedback on research methodology or experiments, supporting qualitative and thematic data analysis, cleaning and reformating datasets, interpreting results, and assisting with translation.
Specifically, we used Claude in order to format nearly all of our experimental tables and figures, generation of large parts of our source code, and reformulating an abstruse proof we wrote for analyzing the characteristic polynomial of the jacobian of SRGD on the lifted state (see \ref{thm:eigval-geometry}), and for suggestions for directions in our convergence proofs.
We have reviewed all AI-assisted work.
All proofs in which AI assisted in formulating/formatting were verified by the authors, and all of the behavior of the source code written by AI was verified by the authors as well. 
We take responsibility for the final content of this work, including text, claims, or artifacts produced with the aid of generative AI.


\bibliography{sample_paper}

@article{hochreiter1997flat,
  title   = {Flat Minima},
  author  = {Hochreiter, Sepp and Schmidhuber, J{\"u}rgen},
  journal = {Neural Computation},
  volume  = {9},
  number  = {1},
  pages   = {1--42},
  year    = {1997},
  doi     = {10.1162/neco.1997.9.1.1}
}

@inproceedings{neyshabur2017exploring,
  title     = {Exploring Generalization in Deep Learning},
  author    = {Neyshabur, Behnam and Bhojanapalli, Srinadh and McAllester, David and Srebro, Nathan},
  booktitle = {Advances in Neural Information Processing Systems},
  volume    = {30},
  year      = {2017}
}

@inproceedings{bahri2022sam,
  title     = {Sharpness-Aware Minimization Improves Language Model Generalization},
  author    = {Bahri, Dara and Mobahi, Hossein and Tay, Yi},
  booktitle = {Proceedings of the 60th Annual Meeting of the Association for Computational Linguistics},
  pages     = {7360--7371},
  year      = {2022},
  publisher = {Association for Computational Linguistics},
  doi       = {10.18653/v1/2022.acl-long.508}
}

@inproceedings{keskar2017large,
  title     = {On Large-Batch Training for Deep Learning: Generalization Gap and Sharp Minima},
  author    = {Keskar, Nitish Shirish and Mudigere, Dheevatsa and Nocedal, Jorge and Smelyanskiy, Mikhail and Tang, Ping Tak Peter},
  booktitle = {International Conference on Learning Representations},
  year      = {2017},
  url       = {https://openreview.net/forum?id=H1oyRlYgg}
}

@article{wen2022does,
  title={How does sharpness-aware minimization minimize sharpness?},
  author={Wen, Kaiyue and Ma, Tengyu and Li, Zhiyuan},
  journal={arXiv preprint arXiv:2211.05729},
  year={2022}
}

@inproceedings{mcallester1998some,
  title={Some pac-bayesian theorems},
  author={McAllester, David A},
  booktitle={Proceedings of the eleventh annual conference on Computational learning theory},
  pages={230--234},
  year={1998}
}

@article{foret2020sharpness,
  title={Sharpness-aware minimization for efficiently improving generalization},
  author={Foret, Pierre and Kleiner, Ariel and Mobahi, Hossein and Neyshabur, Behnam},
  journal={arXiv preprint arXiv:2010.01412},
  year={2020}
}

@inproceedings{dinh2017sharp,
  title     = {Sharp Minima Can Generalize For Deep Nets},
  author    = {Dinh, Laurent and Pascanu, Razvan and Bengio, Samy and Bengio, Yoshua},
  booktitle = {Proceedings of the 34th International Conference on Machine Learning},
  series    = {Proceedings of Machine Learning Research},
  volume    = {70},
  pages     = {1019--1028},
  year      = {2017},
  publisher = {PMLR},
  url       = {https://proceedings.mlr.press/v70/dinh17b.html}
}

@article{zhao2026exploring,
  title={Exploring landscapes for better minima along valleys},
  author={Zhao, Tong and Li, Jiacheng and Zhou, Yuanchang and Tan, Guangming and Jia, Weile},
  journal={Advances in Neural Information Processing Systems},
  volume={38},
  pages={171496--171547},
  year={2026}
}

@inproceedings{na2022trainflat,
  title     = {Train Flat, Then Compress: Sharpness-Aware Minimization Learns More Compressible Models},
  author    = {Na, Clara and Mehta, Sanket Vaibhav and Strubell, Emma},
  booktitle = {Findings of the Association for Computational Linguistics: EMNLP 2022},
  pages     = {4909--4936},
  year      = {2022},
  address   = {Abu Dhabi, United Arab Emirates},
  publisher = {Association for Computational Linguistics},
  doi       = {10.18653/v1/2022.findings-emnlp.361},
  url       = {https://aclanthology.org/2022.findings-emnlp.361/}
}

@inproceedings{izmailov2018swa,
  title     = {Averaging Weights Leads to Wider Optima and Better Generalization},
  author    = {Izmailov, Pavel and Podoprikhin, Dmitrii and Garipov, Timur and Vetrov, Dmitry and Wilson, Andrew Gordon},
  booktitle = {Proceedings of the 34th Conference on Uncertainty in Artificial Intelligence},
  year      = {2018},
  url       = {https://arxiv.org/abs/1803.05407}
}

@inproceedings{wortsman2022modelsoups,
  title     = {Model Soups: Averaging Weights of Multiple Fine-Tuned Models Improves Accuracy Without Increasing Inference Time},
  author    = {Wortsman, Mitchell and Ilharco, Gabriel and Gadre, Samir Yitzhak and Roelofs, Rebecca and Gontijo-Lopes, Raphael and Morcos, Ari S. and Namkoong, Hongseok and Farhadi, Ali and Carmon, Yair and Kornblith, Simon and Schmidt, Ludwig},
  booktitle = {Proceedings of the 39th International Conference on Machine Learning},
  series    = {Proceedings of Machine Learning Research},
  volume    = {162},
  pages     = {23965--23998},
  year      = {2022},
  publisher = {PMLR},
  url       = {https://proceedings.mlr.press/v162/wortsman22a.html}
}

@article{kalra2026scalable,
  title={A Scalable Measure of Loss Landscape Curvature for Analyzing the Training Dynamics of LLMs},
  author={Kalra, Dayal Singh and Gagnon-Audet, Jean-Christophe and Gromov, Andrey and Mediratta, Ishita and Niu, Kelvin and Miller, Alexander H and Shvartsman, Michael},
  journal={arXiv preprint arXiv:2601.16979},
  year={2026}
}

@article{haddouche2024pac,
  title={A PAC-Bayesian link between generalisation and flat minima},
  author={Haddouche, Maxime and Viallard, Paul and Simsekli, Umut and Guedj, Benjamin},
  journal={arXiv preprint arXiv:2402.08508},
  year={2024}
}

@article{dziugaite2017computing,
  title={Computing nonvacuous generalization bounds for deep (stochastic) neural networks with many more parameters than training data},
  author={Dziugaite, Gintare Karolina and Roy, Daniel M},
  journal={arXiv preprint arXiv:1703.11008},
  year={2017}
}

@article{zhuang2022surrogate,
  title={Surrogate gap minimization improves sharpness-aware training},
  author={Zhuang, Juntang and Gong, Boqing and Yuan, Liangzhe and Cui, Yin and Adam, Hartwig and Dvornek, Nicha and Tatikonda, Sekhar and Duncan, James and Liu, Ting},
  journal={arXiv preprint arXiv:2203.08065},
  year={2022}
}

@inproceedings{kwon2021asam,
  title={Asam: Adaptive sharpness-aware minimization for scale-invariant learning of deep neural networks},
  author={Kwon, Jungmin and Kim, Jeongseop and Park, Hyunseo and Choi, In Kwon},
  booktitle={International conference on machine learning},
  pages={5905--5914},
  year={2021},
  organization={PMLR}
}

@article{mi2022make,
  title={Make sharpness-aware minimization stronger: A sparsified perturbation approach},
  author={Mi, Peng and Shen, Li and Ren, Tianhe and Zhou, Yiyi and Sun, Xiaoshuai and Ji, Rongrong and Tao, Dacheng},
  journal={Advances in Neural Information Processing Systems},
  volume={35},
  pages={30950--30962},
  year={2022}
}

@article{ji2024single,
  title={A single-step, sharpness-aware minimization is all you need to achieve efficient and accurate sparse training},
  author={Ji, Jie and Li, Gen and Fu, Jingjing and Afghah, Fatemeh and Guo, Linke and Yuan, Xiaoyong and Ma, Xiaolong},
  journal={Advances in Neural Information Processing Systems},
  volume={37},
  pages={44269--44290},
  year={2024}
}

@article{becker2024momentum,
  title={Momentum-sam: Sharpness aware minimization without computational overhead},
  author={Becker, Marlon and Altrock, Frederick and Risse, Benjamin},
  journal={arXiv preprint arXiv:2401.12033},
  year={2024}
}

@article{du2021efficient,
  title={Efficient sharpness-aware minimization for improved training of neural networks},
  author={Du, Jiawei and Yan, Hanshu and Feng, Jiashi and Zhou, Joey Tianyi and Zhen, Liangli and Goh, Rick Siow Mong and Tan, Vincent YF},
  journal={arXiv preprint arXiv:2110.03141},
  year={2021}
}

@article{du2022sharpness,
  title={Sharpness-aware training for free},
  author={Du, Jiawei and Zhou, Daquan and Feng, Jiashi and Tan, Vincent and Zhou, Joey Tianyi},
  journal={Advances in Neural Information Processing Systems},
  volume={35},
  pages={23439--23451},
  year={2022}
}

@article{xie2024sampa,
  title={Sampa: Sharpness-aware minimization parallelized},
  author={Xie, Wanyun and Pethick, Thomas and Cevher, Volkan},
  journal={Advances in Neural Information Processing Systems},
  volume={37},
  pages={51333--51357},
  year={2024}
}

@article{panageas2019first,
  title={First-order methods almost always avoid saddle points: The case of vanishing step-sizes},
  author={Panageas, Ioannis and Piliouras, Georgios and Wang, Xiao},
  journal={Advances in Neural Information Processing Systems},
  volume={32},
  year={2019}
}

@article{cohen2021gradient,
  title={Gradient descent on neural networks typically occurs at the edge of stability},
  author={Cohen, Jeremy M and Kaur, Simran and Li, Yuanzhi and Kolter, J Zico and Talwalkar, Ameet},
  journal={arXiv preprint arXiv:2103.00065},
  year={2021}
}

@techreport{krizhevsky2009learning,
  title={Learning multiple layers of features from tiny images},
  author={Krizhevsky, Alex and Hinton, Geoffrey},
  institution={University of Toronto},
  year={2009}
}

@article{zagoruyko2016wide,
  title={Wide residual networks},
  author={Zagoruyko, Sergey and Komodakis, Nikos},
  journal={arXiv preprint arXiv:1605.07146},
  year={2016}
}

@article{fedus2022switch,
  title={Switch transformers: Scaling to trillion parameter models with simple and efficient sparsity},
  author={Fedus, William and Zoph, Barret and Shazeer, Noam},
  journal={Journal of Machine Learning Research},
  volume={23},
  number={120},
  pages={1--39},
  year={2022}
}

@article{simonyan2014very,
  title={Very deep convolutional networks for large-scale image recognition},
  author={Simonyan, Karen and Zisserman, Andrew},
  journal={arXiv preprint arXiv:1409.1556},
  year={2014}
}

@article{hartman1960local,
  title={On local homeomorphisms of Euclidean spaces},
  author={Hartman, Philip},
  journal={Bol. Soc. Mat. Mexicana},
  volume={5},
  number={2},
  pages={220--241},
  year={1960}
}

@inproceedings{he2016deep,
  title={Deep residual learning for image recognition},
  author={He, Kaiming and Zhang, Xiangyu and Ren, Shaoqing and Sun, Jian},
  booktitle={Proceedings of the IEEE conference on computer vision and pattern recognition},
  pages={770--778},
  year={2016}
}

@inproceedings{zhao2022penalizing,
  title={Penalizing gradient norm for efficiently improving generalization in deep learning},
  author={Zhao, Yang and Zhang, Hao and Hu, Xiuyuan},
  booktitle={International conference on machine learning},
  pages={26982--26992},
  year={2022},
  organization={PMLR}
}

@inproceedings{andriushchenko2023modern,
  title={A Modern Look at the Relationship between Sharpness and Generalization},
  author={Andriushchenko, Maksym and Croce, Francesco and M{\"u}ller, Maximilian and Hein, Matthias and Flammarion, Nicolas},
  booktitle={International Conference on Machine Learning},
  year={2023}
}

@article{schliserman2025flat,
  title={Flat Minima and Generalization: Insights from Stochastic Convex Optimization},
  author={Schliserman, Matan and Vansover-Hager, Shira and Koren, Tomer},
  journal={arXiv preprint arXiv:2511.03548},
  year={2025}
}

@article{bartlett2023dynamics,
  title={The Dynamics of Sharpness-Aware Minimization: Bouncing Across Ravines and Drifting Towards Wide Minima},
  author={Bartlett, Peter L. and Long, Philip M. and Bousquet, Olivier},
  journal={Journal of Machine Learning Research},
  volume={24},
  number={316},
  pages={1--36},
  year={2023}
}

\section*{Checklist}

\begin{enumerate}

  \item For all models and algorithms presented, check if you include:
  \begin{enumerate}
    \item A clear description of the mathematical setting, assumptions, algorithm, and/or model. [Yes]
    \item An analysis of the properties and complexity (time, space, sample size) of any algorithm. [Yes]
    \item (Optional) Anonymized source code, with specification of all dependencies, including external libraries. [No]
  \end{enumerate}

  \item For any theoretical claim, check if you include:
  \begin{enumerate}
    \item Statements of the full set of assumptions of all theoretical results. [Yes]
    \item Complete proofs of all theoretical results. [Yes]
    \item Clear explanations of any assumptions. [Yes]
  \end{enumerate}

  \item For all figures and tables that present empirical results, check if you include:
  \begin{enumerate}
    \item The code, data, and instructions needed to reproduce the main experimental results (either in the supplemental material or as a URL). [No]
    \item All the training details (e.g., data splits, hyperparameters, how they were chosen). [Yes]
    \item A clear definition of the specific measure or statistics and error bars (e.g., with respect to the random seed after running experiments multiple times). [Yes]
    \item A description of the computing infrastructure used. (e.g., type of GPUs, internal cluster, or cloud provider). [Yes]
  \end{enumerate}

  \item If you are using existing assets (e.g., code, data, models) or curating/releasing new assets, check if you include:
  \begin{enumerate}
    \item Citations of the creator If your work uses existing assets. [Yes]
    \item The license information of the assets, if applicable. [Not Applicable]
    \item New assets either in the supplemental material or as a URL, if applicable. [Not Applicable]
    \item Information about consent from data providers/curators. [Not Applicable]
    \item Discussion of sensible content if applicable, e.g., personally identifiable information or offensive content. [Not Applicable]
  \end{enumerate}

  \item If you used crowdsourcing or conducted research with human subjects, check if you include:
  \begin{enumerate}
    \item The full text of instructions given to participants and screenshots. [Not Applicable]
    \item Descriptions of potential participant risks, with links to Institutional Review Board (IRB) approvals if applicable. [Not Applicable]
    \item The estimated hourly wage paid to participants and the total amount spent on participant compensation. [Not Applicable]
  \end{enumerate}

\end{enumerate}



\clearpage
\appendix
\thispagestyle{empty}
\onecolumn

\section{Additional Experiments - ViT/Adam}
\label{app:more-tables}

Keeping with the standard of training transformers with Adam or other Adagrad-like optimizers, we also use SRGD to train ViT-7/4 for Imagenet-32 with an agnostic adaptation of SRGD to Adam: We kept all other Adam steps identical, but before the Adam parameter step we pass a modified version of the gradient instead of the raw one calculated in the backward pass $\tilde g_t \gets g_t - I_t \cdot (\zeta/\eta) \cdot \Delta g_t$.

\begin{algorithm}[H]
\caption{Adam-SRGD}
\label{alg:adam_srgd}
\begin{algorithmic}[1]
    \State {\bfseries Input:} Initial weights $w_1$, Adam learning rate $\eta > 0$, gradient momentum $\zeta \ge 0$, Adam parameters $\beta_1, \beta_2 \in [0,1)$, $\varepsilon > 0$
    \State {\bfseries Input:} Loss function $L_S$, Gradient $\nabla L_S$
    \State $m_0 \gets 0,\; v_0 \gets 0$ \Comment{Initialize moments}
    \For{$t = 1$ {\bfseries to} $T$}
        \State $f_t \gets L_S(w_t)$ \Comment{Compute current loss}
        \State $g_t \gets \nabla L_S(w_t)$ \Comment{Compute current gradient}
        \If{$t = 1$}
            \State $I_t \gets 0$ \Comment{No previous iterate}
        \Else
            \State $\Delta w_t \gets w_t - w_{t-1}$ \Comment{Compute displacement}
            \State $\Delta g_t \gets g_t - g_{t-1}$ \Comment{Gradient difference}
            \State $D_t \gets f_t - f_{t-1} - \langle g_{t-1}, \Delta w_t \rangle$
            \State $B_t \gets B_{t-1} + D_t$ \Comment{Accumulated Bregman divergence ($B_1 = 0$)}
            \State $I_t \gets \mathbf{1}_{B_t > 0}$ \Comment{Bregman divergence test}
        \EndIf
        \State $\tilde g_t \gets g_t - I_t \cdot (\zeta/\eta) \cdot \Delta g_t$ \Comment{\textbf{SRGD modification}}
        \State $m_t \gets \beta_1 \cdot m_{t-1} + (1 - \beta_1) \cdot \tilde g_t$ \Comment{1st moment}
        \State $v_t \gets \beta_2 v_{t-1} + (1 - \beta_2)(\tilde g_t \odot \tilde g_t)$ \Comment{2nd moment}
        \State $\hat m_t \gets m_t / (1 - \beta_1^t)$ \Comment{Bias correction}
        \State $\hat v_t \gets v_t / (1 - \beta_2^t)$
        \State $w_{t+1} \gets w_t - \eta \cdot \hat m_t / (\sqrt{\hat v_t} + \varepsilon)$ \Comment{Final update}
    \EndFor
    \State {\bfseries Output:} Final weights $w_{T+1}$
\end{algorithmic}
\end{algorithm}

We report validation accuracy and empirical sharpness for a ViT trained on Imagenet-32. 

\begin{table}[htbp]
\centering
\setlength{\belowcaptionskip}{4pt}
\caption{Top-1 validation accuracy (\%), empirical sharpness and throughput relative to Adam on Imagenet-32 for ViT.}
\label{tab:results-imagenet-vit}
\begin{tabular}{lccc}
\toprule
\textbf{Optimizer} & \textbf{Validation accuracy} & \textbf{Empirical sharpness} & \textbf{Throughput} \\
\midrule
Adam                        & 46.42 ± 0.07 & 713.94 ± 68.077 & 1.00 \\
Adam-SRGD ($\zeta{=}0.232$) & 46.93 ± 0.18 & 332.45 ± 56.139 & 1.00 \\
Adam-MESA                         & 49.19 ± 0.24 & 756.31 ± 61.235 & 0.76 \\
Adam-SAM                          & 49.33 ± 0.35 & 14.86 ± 0.482   & 0.49 \\
\bottomrule
\end{tabular}
\end{table}

\newpage
Similarly to the experiments in the body, we also experiment with different $\zeta$ parameters when training ViT on Imagenet-32. 

\begin{figure}[H]
\centering
\includegraphics[width=\columnwidth]{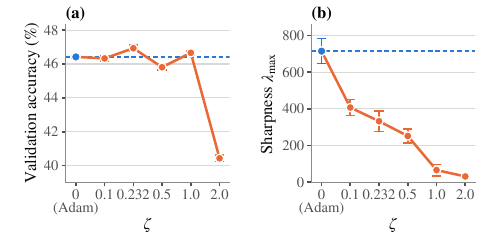}
\caption{Different SRGD $\zeta$ tunings for ViT on Imagenet-32: (a)~top-1 validation accuracy (\%) and (b)~empirical sharpness, mean $\pm$ std over seeds (in (a) the std is smaller than the markers). The leftmost point and the dashed line are Adam ($\zeta=0$).}
\label{fig:zeta-vit}
\end{figure}




\newpage

\section{Experimental hyperparameters and settings}
\label{sec:hyperparameters}

All runs use cosine annealing of the learning rate from its peak to a floor of $0$, with a 5-epoch warmup  for 200 epochs; results are averaged over 4 seeds and appended with the standard deviation written as $\pm \text{std}$. For MESA, $\lambda$ is the coefficient of the KL trajectory loss, $\tau$ the distillation temperature and $\beta_{\mathrm{EMA}}$ the decay of the EMA teacher; the KL term is applied during epochs $30$--$169$ only.

\subsection{Main SGD-based Experiments}


\begin{table}[htbp]
\centering
\setlength{\belowcaptionskip}{4pt}
\caption{Hyperparameter settings for the SGD-based experiments. $\eta$ denotes the current learning rate under the scheduler and $\eta_{\max}$ its peak. SRGD uses the practical update of Section~\ref{sec:experiments}; HALF-SAM is SAM with half the training budget. }
\label{tab:hyperparams-sgd}
\small
\setlength{\tabcolsep}{5pt}
\begin{tabular}{lllll}
\toprule
Method & Dataset & Peak LR & Momentum & Method-specific \\
\midrule
\multicolumn{5}{l}{\textit{ResNet-56 / VGG-16-BN (200 epochs, single L40S GPU)}} \\
SGD      & CIFAR-10/100 & 1.0  & 0.9 & --- \\
SRGD     & CIFAR-10     & 1.0  &  0.9   & $\zeta = 0.5\,\eta\,(\eta/\eta_{\max})$ \\
SRGD     & CIFAR-100    & 1.0  &   0.9  & $\zeta = 0.2\,\eta\,(\eta/\eta_{\max})$ \\
SAM      & CIFAR-10/100 & 1.0  &   0.9  & $\rho = 0.15$ \\
HALF-SAM & CIFAR-10/100 & 1.0  &   0.9  & $\rho = 0.15$, 100 epochs \\
\midrule
\multicolumn{5}{l}{\textit{WRN-28-10 (200 epochs, single H200 GPU)}} \\
SGD      & CIFAR-10/100 & 1.0  & 0.9 & --- \\
SRGD     & CIFAR-10/100 &1.0   & 0.9 & $\zeta = 0.1$ \\
SAM      & CIFAR-10/100 & 1.0  & 0.9& $\rho = 0.15$ \\
HALF-SAM & CIFAR-10/100 & 1.0  & 0.9 & $\rho = 0.15$, 100 epochs \\
MESA     & CIFAR-10/100 &1.0   & 0.9& $\lambda = 0.3$, $\tau = 5$, $\beta_{\mathrm{EMA}} = 0.9987$ \\
MSAM     & CIFAR-10/100 & 1.0  & 0.9 & $\rho = 1.5$ \\
\midrule
\multicolumn{5}{l}{\textit{VGG-16-BN (200 epochs, single H200 GPU)}} \\
SGD      & Imagenet-32 & 1.0  & 0.9 & --- \\
SRGD     &Imagenet-32 & 1.0  &0.9 & $\zeta = 0.01$  \\
SAM      & Imagenet-32 & 1.0  &  0.9& $\rho = 0.15 $  \\
MESA     & Imagenet-32 & 1.0  & 0.9& $\lambda = 0.3$, $\tau = 5$, $\beta_{\mathrm{EMA}} = 0.9987$ \\
MSAM     & Imagenet-32 & 1.0  & 0.9 & $\rho = 1.5$ \\
\bottomrule
\end{tabular}
\end{table}

\subsection{Ablation Adam-based Experiments}
\begin{table}[htbp]
\centering
\setlength{\belowcaptionskip}{4pt}
\caption{Hyperparameter settings for the ViT experiments on Imagenet-32 on a single H200 GPU.}
\label{tab:hyperparams-adam}
\small
\setlength{\tabcolsep}{5pt}
\begin{tabular}{lllll}
\toprule
Method  & Peak LR & $(\beta_1, \beta_2)$ & Method-specific \\
\midrule
Adam      &  0.001 & (0.9, 0.999) & --- \\
Adam-SRGD & 0.001  & (0.9, 0.999) & $\zeta = 0.232$  \\
SAM       &  0.001  & (0.9, 0.999) & $\rho = $ 0.15 \\
MESA      &   0.001 & (0.9, 0.999) &  $\lambda = 0.3$, $\tau = 5$, $\beta_{\mathrm{EMA}} = 0.9987$ \\
\bottomrule
\end{tabular}
\end{table}

\newpage
\section{Notation}
\label{app:notation}

We collect here the notation used throughout the paper and the appendix.
\label{notations}
\begin{center}
\renewcommand{\arraystretch}{1.35}
\begin{tabular}{ll}
  \toprule
  \textbf{Notation}& \textbf{Definition}\\
  \midrule
  $d$ & Dimension of the parameter space \\
  $w_t \in \mathbb{R}^d$ & Model weights at iteration $t$ \\
  $L_S : \mathbb{R}^d \to \mathbb{R}$ & Empirical (training) loss \\
  $L^*$ & A lower bound on $L_S$ (e.g., global minimum value) \\
 $x^{(n)}$&Derivative of value $x$ with respect to $t$ to the $n$-th order\\
 $\sigma(A)$&Eigenvalue spectrum of matrix $A$\\
  $\nabla L_S(w)$ & Gradient of $L_S$ at $w$ \\
  $\nabla^2 L_S(w)$ & Hessian of $L_S$ at $w$ \\
  $\|\cdot\|$ & Euclidean norm on $\mathbb{R}^d$; spectral norm for matrices \\
 $D_h(x,y)$&Bregman divergence: $h(x)-h(y)- \langle x-y, \nabla h(y) \rangle$\\
  $\langle\cdot,\cdot\rangle$ & Euclidean inner product on $\mathbb{R}^d$ \\
  $L_1$ & Lipschitz constant of $L_S$: $\|\nabla L_S(w)\| \le L_1$ for all $w$ \\
  $L_2$ & Smoothness constant: $\|\nabla L_S(w) - \nabla L_S(w')\| \le L_2\|w-w'\|$ \\
  $L_3$ & Uniform bound on the third-order derivatives of $L_S$ \\
  $\eta > 0$ & Learning rate (step size) \\
  $\beta \in [0,1)$ & Momentum (heavy-ball) coefficient \\
  $\zeta \ge 0$& Sharpness overdamping scale \\
  $\epsilon > 0$ & Numerical stability constant (divide-by-zero guard) \\
  $v_t = w_t - w_{t-1}$ & Velocity (displacement) at step $t$ \\
  $g_t = \nabla L_S(w_t)$ & Gradient at the current iterate \\
  $d_t$ & Effective descent direction used in the heavy-ball update \\
  $D_t$ & Bregman divergence estimate: $L_S(w_t)-L_S(w_{t-1})-\langle v_t, g_{t-1}\rangle$ \\
  $B_t$ & Accumulated Bregman divergence: $\sum_{s=2}^{t} D_s$ \\
  $y_t$ & Heavy-ball auxiliary iterate (see \Cref{def:aux}) \\
  $\tilde{\eta} = \eta/(1-\beta)$ & Effective step size for the auxiliary iterate \\
  $E(\eta,C,\beta)$ & Inexactness budget (defined in \Cref{lem:hb-bounds}) \\
  $\lambda_i(A)$ & $i$-th eigenvalue of matrix $A$ \\
  \bottomrule
\end{tabular}
\end{center}

\newpage
\section{Supporting Lemmas And Definitions}
\label{app:lemmas}

\begin{definition}[Wide Minima]\label{def:wide-minima}
For an empirical loss function $L_S$, we define $w^*$ $\lambda$-wide minima as local minima of $L_S$ which satisfy:
\begin{equation}
    \|\nabla^2 L_S(w^*)\|\leq\lambda 
\end{equation}
\end{definition}

\begin{lemma}[Sharpness--Hessian bound]\label{lem:sharpness-hessian}
For any local minimum $w^*\in\mathbb{R}^d$ of a training loss $L_S$ whose third-order
derivatives are uniformly bounded,
\[
  \max_{\substack{w \in \mathbb{R}^d,\; \|w-w^*\|<\rho}}
  L_S(w) - L_S(w^*)
  \;\le\;
  \frac{\rho^2}{2}\,\|\nabla^2 L_S(w^*)\| + O(\rho^3).
\]
\end{lemma}

\begin{proof}
Fix $w$ with $\|w-w^*\|\le\rho$.  By the multivariate Taylor theorem with bounded
third-order remainder,
\[
  L_S(w) = L_S(w^*)
    + \langle w-w^*,\nabla L_S(w^*)\rangle
    + \tfrac{1}{2}(w-w^*)^\top \nabla^2 L_S(w^*)(w-w^*)
    + O(\|w-w^*\|^3).
\]
Since $w^*$ is a local minimum, $\nabla L_S(w^*)=0$.  By Cauchy--Schwarz and the
definition of the spectral norm,
\[
  (w-w^*)^\top \nabla^2 L_S(w^*)(w-w^*)
  \le \|w-w^*\|^2\,\|\nabla^2 L_S(w^*)\|
  \le \rho^2\,\|\nabla^2 L_S(w^*)\|.
\]
Taking the maximum over all $w$ with $\|w-w^*\|\le\rho$ gives the claim.
\end{proof}

\begin{lemma}[Noisy descent]\label{lem:noisy-descent}
Let $L_S$ be $L_2$-smooth and $\eta\le 1/L_2$.  Suppose the iterates satisfy
$w_{t+1} = w_t - \eta(g_t+e_t)$ where $g_t=\nabla L_S(w_t)$ and $e_t$ is an arbitrary
error vector.  Then for all $t\ge 1$,
\begin{equation}\label{eq:descent-with-error}
  L_S(w_{t+1}) \le L_S(w_t) - \frac{\eta}{2}\lVert g_t\rVert^2 + \frac{\eta}{2}\lVert e_t\rVert^2.
\end{equation}
\end{lemma}

\begin{proof}
By $L_2$-smoothness descent bound with step $v = -\eta(g_t+e_t)$,
\begin{align}
  L_S(w_{t+1})
  &\le L_S(w_t) - \eta\langle g_t, g_t+e_t\rangle + \frac{L_2\eta^2}{2}\lVert g_t+e_t\rVert^2 \notag\\
  &= L_S(w_t) - \eta\lVert g_t\rVert^2 - \eta\langle g_t,e_t\rangle
     + \frac{L_2\eta^2}{2}\Bigl(\lVert g_t\rVert^2 + 2\langle g_t,e_t\rangle + \lVert e_t\rVert^2\Bigr) \notag\\
  &= L_S(w_t) - \eta\Bigl(1-\frac{L_2\eta}{2}\Bigr)\lVert g_t\rVert^2
     - \eta(1-L_2\eta)\langle g_t,e_t\rangle
     + \frac{L_2\eta^2}{2}\lVert e_t\rVert^2. \label{eq:nd-step1}
\end{align}
Since $\eta\le 1/L_2$, we have $1-L_2\eta\ge 0$.  From Young's inequality
$|\langle g_t,e_t\rangle|\le \tfrac12(\lVert g_t\rVert^2+\lVert e_t\rVert^2)$,
\[
  -\eta(1-L_2\eta)\langle g_t,e_t\rangle
  \le \frac{\eta(1-L_2\eta)}{2}\Bigl(\lVert g_t\rVert^2+\lVert e_t\rVert^2\Bigr).
\]
Substituting and rearranging:
\[
  L_S(w_{t+1})
  \le L_S(w_t)
     - \eta\!(((1-\tfrac{L_2\eta}{2})) - \tfrac{1-L_2\eta}{2})\lVert g_t\rVert^2
     + \eta\!(\tfrac{L_2\eta}{2} + \tfrac{1-L_2\eta}{2})\lVert e_t\rVert^2
\]
\begin{equation}
      = L_S(w_t) - \tfrac{\eta}{2}\lVert g_t\rVert^2 + \tfrac{\eta}{2}\lVert e_t\rVert^2,
\end{equation}

\end{proof}

\begin{definition}[Momentum auxiliary iterate]\label{def:aux}
For any series with an update rule of the form:
\begin{equation}
    w_{t+1}=w_t-\eta\cdot d_t+\beta\cdot(w_t-w_{t-1})
\end{equation}
With $\beta \in [0,1)$ and velocity $v_t = w_t - w_{t-1}$, define
\begin{equation}\label{eq:aux}
  y_t := w_t + \frac{\beta}{1-\beta}\,v_t.
\end{equation}
\end{definition}

\begin{lemma}[Momentum Auxiliary Update Rule]\label{lem:hb-reduction}
Let $y_t$ be as in \Cref{def:aux} and $\tilde\eta := \eta/(1-\beta)$.  It satisfies:
\begin{equation}\label{eq:hb-onestep}
  y_{t+1} = y_t - \tilde\eta\,d_t.
\end{equation}
\end{lemma}

\begin{proof}
From the update rule, $v_{t+1} = w_{t+1}-w_t = \beta v_t - \eta d_t$.  Then
\begin{align*}
  y_{t+1}
  &= w_{t+1} + \frac{\beta}{1-\beta}v_{t+1}
   = w_t + v_{t+1} + \frac{\beta}{1-\beta}v_{t+1}
   = w_t + \frac{1}{1-\beta}v_{t+1} \\
  &= w_t + \frac{1}{1-\beta}(\beta v_t - \eta d_t)
   = w_t + \frac{\beta}{1-\beta}v_t - \frac{\eta}{1-\beta}d_t
   = y_t - \tilde\eta\,d_t.
\end{align*}
\end{proof}

\begin{lemma}[Velocity and inexactness bound]\label{lem:hb-bounds}
Let $L_S$ be an $L_2$-smooth, $L_1$-Lipschitz empirical loss. Run \ref{alg:cc_momentum}, formulated for using the momentum auxilary update formulas: $w_{t+1} = w_t - \eta\,d_t + \beta v_t$ such that $d_t = (1-\zeta/\eta)\,g_t + (\zeta/\eta)\,g_{t-1}$. Assume $\eta \ge \zeta \ge 0$
and $\beta \in [0,1)$. Then for all $t \ge 1$,
\begin{equation}\label{eq:vel-bound}
  \|v_t\| \;\le\; \frac{\eta L_1}{1-\beta}.
\end{equation}
Writing $d_t = \nabla L_S(y_t) + r_t$, such that
\begin{equation}\label{eq:rt-def}
  r_t \;=\;
  {\bigl(d_t - \nabla L_S(w_t)\bigr)}
  \;+\;
  {\bigl(\nabla L_S(w_t) - \nabla L_S(y_t)\bigr)}
\end{equation}
It satisfies
\begin{equation}\label{eq:E-bound}
  \|r_t\| \;\le\; L_1 L_2 \!\left(\frac{\zeta}{1-\beta} \;+\; \frac{\eta\beta}{(1-\beta)^2}\right)
  \;=:\; E(\eta, \zeta, \beta).
\end{equation}
\end{lemma}

\begin{proof}

Since  $v_{t+1} = \beta v_t - \eta d_t$ and $\frac{\zeta}{\eta}<1$, it follows:
\[
  \|d_t\| \;\le\; (1-\zeta/\eta)\|g_t\| + (\zeta/\eta)\|g_{t-1}\| \;\le\; L_1.
\]
Therefore, $\|v_{t+1}\| \le \beta\|v_t\| + \eta L_1$. With $\|v_1\| = \eta\|g_0\| \le \eta L_1$,
induction yields \eqref{eq:vel-bound}.

Using $d_t - g_t = -(\zeta/\eta)(g_t - g_{t-1})$ together with $L_2$-smoothness,
\[
  \|d_t - \nabla L_S(w_t)\|
  \;=\; \frac{\zeta}{\eta}\,\|g_t - g_{t-1}\|
  \;\le\; \frac{\zeta}{\eta}\, L_2\, \|w_t - w_{t-1}\|
  \;=\; \frac{\zeta}{\eta}\, L_2\, \|v_t\|.
\]
Using $L_2$-smoothness and $\|w_t - y_t\| = \frac{\beta}{1-\beta}\|v_t\|$ from \eqref{eq:aux} gives us
\[
  \|\nabla L_S(w_t) - \nabla L_S(y_t)\|
  \;\le\; L_2\,\|w_t - y_t\|
  \;=\; \frac{\beta\,L_2}{1-\beta}\,\|v_t\|.
\]
Combining with the triangle inequality and the velocity bound \eqref{eq:vel-bound},
\begin{align*}
  \|r_t\|
  &\;\le\; \frac{\zeta\,L_2}{\eta}\,\|v_t\| + \frac{\beta\,L_2}{1-\beta}\,\|v_t\|
   \;=\; L_2 \|v_t\| \left[\frac{\zeta}{\eta} + \frac{\beta}{1-\beta}\right] \\
  &\;\le\; L_2 \cdot \frac{\eta L_1}{1-\beta} \cdot \left[\frac{\zeta}{\eta} + \frac{\beta}{1-\beta}\right]
   \;=\; L_1 L_2 \left[\frac{\zeta}{1-\beta} + \frac{\eta\beta}{(1-\beta)^2}\right],
\end{align*}

\end{proof}

\section{Theoretical Connections Between Sharpness and Generalization}

An essential theorem used to show the theoretical advantages of wide minima of the empirical loss for classification models comes in the form of:

\begin{theorem}[PAC-Bayes Bound \cite{mcallester1998some}]
Let $P$ be a prior distribution over a hypothesis class $\mathcal{H}$, and let 
$Q$ be a posterior distribution over $\mathcal{H}$ (possibly data dependent, possibly random noise dependent, or both). 
For any probability measure on the instance space, and any bounded loss function 
$\ell: \mathcal{H} \times \mathcal{X} \to [0,1]$, we have that with probability 
at least $1-\delta$ over a sample $S$ of $m$ instances drawn i.i.d. from 
distribution $D$:
\begin{equation}
\mathbb{E}_{h \sim Q}[L_D(h)] \leq \mathbb{E}_{h \sim Q}[L_S(h)] + \sqrt{\frac{\text{KL}(Q \| P) + \ln \frac{1}{\delta}}{2m}}
\end{equation}
Such that:
\begin{itemize}
  \item $L_D(h) = \mathbb{E}_{(x,y) \sim D}[\ell(h(x), y)]$: the population loss
  \item $L_S(h) = \frac{1}{m} \sum_{i=1}^m \ell(h(x_i), y_i)$:  the empirical loss
  \item $\text{KL}(Q \| P) = \mathbb{E}_{h \sim Q}\left[\ln \frac{Q(h)}{P(h)}\right]$: the Kullback--Leibler divergence
  \item $m$:  the number of training samples
  \item $\delta \in (0,1)$:  a confidence parameter
\end{itemize}
\end{theorem} 
Flat minima of  $L_S(h)$ on $\mathcal{H}$ help bound the RHS by providing a coarse bound on $\mathbb{E}_{h \sim Q,\,\|h-\bar h\|<\rho}[L_S(h)]\leq\max_{\|h-\bar h\|<\rho}L_S(h)$, where $\bar h := \mathbb{E}_{h \sim Q}[h]$.

\section{Nonconvex Stationarity}
\label{app:nonconvex}

Here, we show the most basic provable property of nonconvex optimization methods - nonconvex stationarity. That is, when the iterates of our optimization method are run with the right tuning parameters, the average gradient of our loss function over the iterates approaches zero over time. We show such convergence at a rate identical to regular SGD with momentum, on the auxiliary sequence of iterates identical to the one in which stationarity is proved on SGD w/momentum.

The regularization term of SRGD couples two consecutive stochastic gradients, so the noise that enters the auxiliary update, $\Xi_t$ below, contains the lagged noise $\xi_{t-1}$ and is \emph{not} conditionally zero-mean. We first show that this lag only costs a term of second order in the step size (\Cref{lem:lagged-noise}); this is what allows us to recover the $O(1/\sqrt{T})$ rate of SGD with momentum for an $O(1)$ noise magnitude, in both the nonconvex and the convex setting.

Throughout this section and the next, we run \Cref{alg:cc_momentum} with a noisy gradient observation oracle
$\hat g_t = \nabla L_S(w_t) + \xi_t$ satisfying:
\begin{enumerate}
  \item $\mathbb{E}[\xi_t \mid \mathcal{F}_t] = 0$ and
        $\mathbb{E}[\|\xi_t\|^2 \mid \mathcal{F}_t] \le \sigma^2$, where
        $\mathcal{F}_t := \sigma(w_1, \ldots, w_t, \xi_1, \ldots, \xi_{t-1})$
        and the noises across iterations are mutually independent;
  \item the almost-sure boundedness condition $\|\hat g_t\| \le G$ a.s.\ for all $t$ (without loss of generality $G \ge L_1$).
\end{enumerate}
The initialization $w_1 = w_0 - \eta\nabla L_S(w_0)$ of \Cref{alg:cc_momentum} uses the exact gradient, i.e.\ $\xi_0 = 0$.
The algorithm uses noisy gradients to form
\[
  \hat d_t \;=\; \bigl(1-\tfrac{\zeta}{\eta}\bigr)\hat g_t + \tfrac{\zeta}{\eta}\hat g_{t-1}
       \;=\; d_t + \Xi_t,
  \qquad
  \Xi_t \;:=\; \bigl(1-\tfrac{\zeta}{\eta}\bigr)\xi_t + \tfrac{\zeta}{\eta}\,\xi_{t-1},
\]
where $d_t = (1-\zeta/\eta)\nabla L_S(w_t) + (\zeta/\eta)\nabla L_S(w_{t-1})$ uses the true
gradients. By \Cref{lem:hb-reduction}, the auxiliary sequence satisfies
$y_{t+1} = y_t - \tilde\eta\,\hat d_t$ with $\tilde\eta = \eta/(1-\beta)$. Writing $r_t := d_t - \nabla L_S(y_t)$ for the deterministic-gradient inexactness,
\begin{equation}\label{eq:aux-noisy-step}
  y_{t+1} \;=\; y_t - \tilde\eta\bigl(\nabla L_S(y_t) + r_t + \Xi_t\bigr).
\end{equation}
We also use the \emph{effective gradient-noise level}
\begin{equation}\label{eq:sigma-eff}
  \sigma_{\mathrm{eff}}^2
  \;:=\; \left[\bigl(1-\tfrac{\zeta}{\eta}\bigr)^2 + \bigl(\tfrac{\zeta}{\eta}\bigr)^2\right]\sigma^2
  \;\le\; \sigma^2,
\end{equation}
with equality only at $\zeta \in \{0,\eta\}$ and minimum $\sigma_{\mathrm{eff}}^2 = \sigma^2/2$ at
$\zeta = \eta/2$, and the inexactness budget
\begin{equation}\label{eq:E-stoch}
  E_G(\eta,\zeta,\beta) \;:=\; L_2\, G \!\left(\frac{\zeta}{1-\beta} + \frac{\eta\beta}{(1-\beta)^2}\right).
\end{equation}

\begin{lemma}[Lagged noise]\label{lem:lagged-noise}
Let $L_S$ be $L_2$-smooth and take $\eta \ge \zeta \ge 0$, $\beta \in [0,1)$. Define the iterate $y_t$ with the gradient noise from iterate $t-1$ removed:
\begin{equation}\label{eq:z-def}
  z_t \;:=\; y_t + \tilde\eta\Bigl(1-\frac{\zeta}{\eta}\Bigr)\xi_{t-1}.
\end{equation}
Then $z_t$ is known deterministically by $\mathcal{F}_{t-1}$, and for every $t \ge 1$:
\begin{enumerate}
  \item $\mathbb{E}\|\Xi_t\|^2 \le \sigma_{\mathrm{eff}}^2$;
  \item $\bigl|\mathbb{E}\langle \Xi_t, \nabla L_S(y_t)\rangle\bigr|
         \;\le\; \tilde\eta\,\frac{\zeta}{\eta}\Bigl(1-\frac{\zeta}{\eta}\Bigr) L_2\,\sigma^2$;
  \item for any fixed $w^\star$,
        $-\mathbb{E}\langle \Xi_t, y_t - w^\star\rangle
         \;=\; \tilde\eta\,\frac{\zeta}{\eta}\Bigl(1-\frac{\zeta}{\eta}\Bigr)\mathbb{E}\|\xi_{t-1}\|^2
         \;\le\; \tilde\eta\,\frac{\zeta}{\eta}\Bigl(1-\frac{\zeta}{\eta}\Bigr)\sigma^2$.
\end{enumerate}
\end{lemma}

\begin{proof}
By \eqref{eq:aux-noisy-step} at step $t-1$,
\[
  z_t \;=\; y_{t-1} - \tilde\eta\Bigl(\nabla L_S(y_{t-1}) + r_{t-1} + \frac{\zeta}{\eta}\,\xi_{t-2}\Bigr),
\]
which depends only on $w_{t-1}, w_{t-2}$ and $\xi_{t-2}$; hence $z_t$ is $\mathcal{F}_{t-1}$-measurable (for $t=1$, $\xi_0 = 0$ and $z_1 = y_1$ is deterministic).

(1) Since the noises across iterations are mutually independent and zero-mean,
\begin{align*}
  \mathbb{E}\|\Xi_t\|^2
  &= \bigl(1-\tfrac{\zeta}{\eta}\bigr)^2 \mathbb{E}\|\xi_t\|^2
   + 2\bigl(1-\tfrac{\zeta}{\eta}\bigr)\tfrac{\zeta}{\eta}\,\mathbb{E}\langle\xi_t,\xi_{t-1}\rangle
   + \bigl(\tfrac{\zeta}{\eta}\bigr)^2 \mathbb{E}\|\xi_{t-1}\|^2 \\
  &\le \bigl[\bigl(1-\tfrac{\zeta}{\eta}\bigr)^2 + \bigl(\tfrac{\zeta}{\eta}\bigr)^2\bigr]\sigma^2
   \;=\; \sigma_{\mathrm{eff}}^2,
\end{align*}
where the cross term vanishes because $\mathbb{E}[\xi_t \mid \mathcal{F}_t] = 0$ and
$\xi_{t-1}$ is $\mathcal{F}_t$-measurable.

(2) We know by definition that $\mathbb{E}[\langle\xi_t,\nabla L_S(y_t)\rangle\mid\mathcal{F}_t]=0$, since $y_t$ is $\mathcal{F}_t$-measurable. However, this still leaves us with $\mathbb{E}[\Xi_t\mid\mathcal{F}_t]=\frac{\zeta}{\eta}\xi_{t-1}$. We mitigate this by splitting the conditional expectation to $\mathcal{F}_t$ and $\mathcal{F}_{t-1}$:
\begin{align*}
  \mathbb{E}\bigl[\langle\Xi_t,\nabla L_S(y_t)\rangle\bigr]
  &= \mathbb{E}\Bigl[\mathbb{E}\bigl[\langle\bigl(1-\tfrac{\zeta}{\eta}\bigr)\xi_t,\nabla L_S(y_t)\rangle \mid \mathcal{F}_t\bigr]\Bigr] \\
  &\quad + \mathbb{E}\Bigl[\mathbb{E}\bigl[\langle\tfrac{\zeta}{\eta}\xi_{t-1},\nabla L_S(y_t)\rangle \mid \mathcal{F}_{t-1}\bigr]\Bigr] \\
  &= \mathbb{E}\Bigl[\mathbb{E}\bigl[\langle\tfrac{\zeta}{\eta}\xi_{t-1},\nabla L_S(y_t)\rangle \mid \mathcal{F}_{t-1}\bigr]\Bigr].
\end{align*}
Since $z_t$ is known deterministically by $\mathcal{F}_{t-1}$,
\[
  \mathbb{E}\Bigl[\mathbb{E}\bigl[\langle\tfrac{\zeta}{\eta}\xi_{t-1},\nabla L_S(z_t)\rangle \mid \mathcal{F}_{t-1}\bigr]\Bigr] = 0.
\]
Therefore, using $L_2$-smoothness and $\|y_t - z_t\| = \tilde\eta(1-\zeta/\eta)\|\xi_{t-1}\|$,
\begin{align*}
  \bigl|\mathbb{E}\bigl[\langle\Xi_t,\nabla L_S(y_t)\rangle\bigr]\bigr|
  &= \Bigl|\mathbb{E}\Bigl[\mathbb{E}\bigl[\langle\tfrac{\zeta}{\eta}\xi_{t-1},\nabla L_S(y_t)-\nabla L_S(z_t)\rangle \mid \mathcal{F}_{t-1}\bigr]\Bigr]\Bigr| \\
  &\le \mathbb{E}\Bigl[\tilde\eta\,\tfrac{\zeta}{\eta}\bigl(1-\tfrac{\zeta}{\eta}\bigr)L_2\|\xi_{t-1}\|^2\Bigr]
   \;\le\; \tilde\eta\,\tfrac{\zeta}{\eta}\bigl(1-\tfrac{\zeta}{\eta}\bigr)L_2\,\sigma^2.
\end{align*}

(3) Likewise, $\mathbb{E}\langle\xi_t, y_t - w^\star\rangle = 0$ and $\mathbb{E}\langle\xi_{t-1}, z_t - w^\star\rangle = 0$, so substituting $y_t = z_t - \tilde\eta(1-\zeta/\eta)\xi_{t-1}$,
\begin{align*}
  -\mathbb{E}\langle\Xi_t, y_t - w^\star\rangle
  &= -\tfrac{\zeta}{\eta}\,\mathbb{E}\langle\xi_{t-1},\, z_t - w^\star - \tilde\eta\bigl(1-\tfrac{\zeta}{\eta}\bigr)\xi_{t-1}\rangle \\
  &= \tilde\eta\,\tfrac{\zeta}{\eta}\bigl(1-\tfrac{\zeta}{\eta}\bigr)\mathbb{E}\|\xi_{t-1}\|^2
  \;\le\; \tilde\eta\,\tfrac{\zeta}{\eta}\bigl(1-\tfrac{\zeta}{\eta}\bigr)\sigma^2.
\end{align*}
\end{proof}

\begin{theorem}[Nonconvex stationarity --- formal]\label{thm:nonconvex-noisy-formal}
Let $L_S$ be $L_2$-smooth, $L_1$-Lipschitz, and lower bounded by $L^*$.
Run \Cref{alg:cc_momentum} with the noisy gradient oracle above.
Take $\eta/(1-\beta) \le 1/(4L_2)$, $\eta \ge \zeta \ge 0$, and $\beta \in [0,1)$.
Then for every $T \ge 1$,
\begin{equation}\label{eq:avg-bound-noisy}
\begin{aligned}
  \frac{1}{T}\sum_{t=1}^T \mathbb{E}\lVert\nabla L_S(y_t)\rVert^2
  \;\le\;&
  \frac{4\bigl(L_S(y_1)-L^*\bigr)}{\tilde\eta\, T}
  \;+\; 6\,E_G(\eta,\zeta,\beta)^2 \\
  &+\; 4L_2\tilde\eta\left[2\sigma_{\mathrm{eff}}^2 + \frac{\zeta}{\eta}\Bigl(1-\frac{\zeta}{\eta}\Bigr)\sigma^2\right],
\end{aligned}
\end{equation}
where $\tilde\eta = \eta/(1-\beta)$, and the last bracket equals $\bigl[2 - 3\tfrac{\zeta}{\eta}(1-\tfrac{\zeta}{\eta})\bigr]\sigma^2 \le 2\sigma^2$.
Setting $\eta, \zeta = \Theta(1/\sqrt{T})$, the RHS is $O(1/\sqrt{T})$ for an $O(1)$ noise magnitude $\sigma$, matching SGD with momentum.
\end{theorem}

\begin{proof}
Since $\zeta \le \eta$, $\hat d_t$ is a convex combination
of $\hat g_t$ and $\hat g_{t-1}$, hence the assumption $\|\hat g_t\| \le G$ a.s.\ yields
$\|\hat d_t\| \le G$ a.s. Following the proof of \Cref{lem:hb-bounds} pathwise with
$\hat d_t$ in place of $d_t$, the velocity recurrence
$v_{t+1} = \beta v_t - \eta\,\hat d_t$ together with the initialization
$\|v_1\| = \eta\|\nabla L_S(w_0)\| \le \eta L_1 \le \eta G$ and induction gives
\[
  \|v_t\| \;\le\; \frac{\eta\, G}{1-\beta}
  \qquad \text{almost surely, for all } t \ge 1.
\]
As in the proof of \Cref{lem:hb-bounds}, $L_2$-smoothness gives
$\|d_t - \nabla L_S(w_t)\| \le (\zeta/\eta) L_2 \|v_t\|$ and
$\|\nabla L_S(w_t) - \nabla L_S(y_t)\| \le L_2 (\beta/(1-\beta)) \|v_t\|$. Combining with the
pathwise velocity bound,
\begin{equation}\label{eq:rt-pathwise}
  \|r_t\| \;\le\; L_2\,\|v_t\|\!\left[\frac{\zeta}{\eta} + \frac{\beta}{1-\beta}\right]
         \;\le\; L_2\, G\!\left[\frac{\zeta}{1-\beta} + \frac{\eta\beta}{(1-\beta)^2}\right]
         \;=\; E_G(\eta,\zeta,\beta) \quad \text{a.s.}
\end{equation}

Using $L_2$-smoothness along the auxiliary step \eqref{eq:aux-noisy-step},
\begin{align*}
  L_S(y_{t+1}) \;\le\; L_S(y_t) &- \tilde\eta\,\langle\nabla L_S(y_t),\nabla L_S(y_t)+r_t+\Xi_t\rangle \\
  &+ \frac{L_2\tilde\eta^2}{2}\,\|\nabla L_S(y_t)+r_t+\Xi_t\|^2.
\end{align*}
Using
\begin{gather*}
  -\langle\nabla L_S(y_t),r_t\rangle \;\le\; \frac{1}{4}\|\nabla L_S(y_t)\|^2 + \|r_t\|^2, \\
  \|\nabla L_S(y_t)+r_t+\Xi_t\|^2 \;\le\; 2\|\nabla L_S(y_t)\|^2 + 4\|r_t\|^2 + 4\|\Xi_t\|^2,
\end{gather*}
and \Cref{lem:lagged-noise}(2) for the cross term $-\tilde\eta\,\mathbb{E}\langle\nabla L_S(y_t),\Xi_t\rangle$, we obtain after taking total expectation
\begin{align*}
  \mathbb{E}[L_S(y_{t+1})]
  &\le \mathbb{E}[L_S(y_t)]
   + \Bigl(-\frac{3\tilde\eta}{4} + L_2\tilde\eta^2\Bigr)\mathbb{E}\|\nabla L_S(y_t)\|^2
   + \bigl(\tilde\eta + 2L_2\tilde\eta^2\bigr)\mathbb{E}\|r_t\|^2 \\
  &\quad + 2L_2\tilde\eta^2\,\mathbb{E}\|\Xi_t\|^2
   + \tilde\eta^2\sigma^2\frac{\zeta}{\eta}\Bigl(1-\frac{\zeta}{\eta}\Bigr)L_2 .
\end{align*}
We additionally have $\mathbb{E}\|\Xi_t\|^2 \le \sigma_{\mathrm{eff}}^2$ by \Cref{lem:lagged-noise}(1) and $\|r_t\| \le E_G(\eta,\zeta,\beta)$ by \eqref{eq:rt-pathwise}.
Therefore, for $\tilde\eta L_2 \le \frac{1}{4}$,
\begin{equation}\label{eq:aux-descent-noisy}
\begin{aligned}
  \mathbb{E}[L_S(y_{t+1})]
  \;\le\; \mathbb{E}[L_S(y_t)]
   &- \frac{\tilde\eta}{4}\,\mathbb{E}\|\nabla L_S(y_t)\|^2
   + \frac{3\tilde\eta}{2}\,E_G(\eta,\zeta,\beta)^2 \\
   &+ L_2\tilde\eta^2\left[2\sigma_{\mathrm{eff}}^2 + \frac{\zeta}{\eta}\Bigl(1-\frac{\zeta}{\eta}\Bigr)\sigma^2\right].
\end{aligned}
\end{equation}
Summing from $t=1$ to $T$, using $L_S(y_{T+1}) \ge L^*$,
\begin{align*}
  \frac{\tilde\eta}{4}\sum_{t=1}^T \mathbb{E}\lVert\nabla L_S(y_t)\rVert^2
  \le L_S(y_1) - L^* &+ \frac{3T\tilde\eta}{2}E_G(\eta,\zeta,\beta)^2 \\
  &+ T L_2\tilde\eta^2\left[2\sigma_{\mathrm{eff}}^2 + \frac{\zeta}{\eta}\Bigl(1-\frac{\zeta}{\eta}\Bigr)\sigma^2\right].
\end{align*}
Dividing both sides by $\tilde\eta T/4$ yields \eqref{eq:avg-bound-noisy}. Finally, with $\eta,\zeta = \Theta(1/\sqrt{T})$ the first term is $O(1/\sqrt{T})$, $E_G(\eta,\zeta,\beta)^2 = O(1/T)$ and $L_2\tilde\eta\sigma^2 = O(\sigma^2/\sqrt{T})$, which gives the stated rate.
\end{proof}

\section{Convex Convergence}

\begin{theorem}[Convex Convergence, Noisy - Formal]\label{thm:cvx-hb-noisy}
Let $L_S$ be convex, $L_2$-smooth, $L_1$-Lipschitz, minimized by $w^*$.
Assume the auxiliary iterates \ref{def:aux} of SRGD \ref{alg:cc_momentum} are bounded by
$\|y_t - w^\star\| \le R$.
Run SRGD with the noisy gradient oracle of \Cref{app:nonconvex}.
Take $\zeta \in [0,\eta]$, $\beta \in [0,1)$ and step size $\eta$. Let
$\tilde\eta = \eta/(1-\beta)$, $E_G(\eta,\zeta,\beta)$ and $\sigma_{\mathrm{eff}}^2$ be as in \eqref{eq:E-stoch} and \eqref{eq:sigma-eff}, and define
$\bar y_T := \frac{1}{T}\sum_{t=1}^T y_t$. Then
\begin{equation}\label{eq:cvx-hb-noisy}
\begin{aligned}
  \mathbb{E}[L(\bar y_T)] - L^*
  \le\; &\frac{\|y_1 - w^\star\|^2}{2\tilde\eta T}
    + R\cdot E_G(\eta, \zeta, \beta)
    + \tilde\eta\bigl(L_1 + E_G(\eta,\zeta,\beta)\bigr)^2 \\
    &+ \tilde\eta\left[\sigma_{\mathrm{eff}}^2 + \frac{\zeta}{\eta}\Bigl(1-\frac{\zeta}{\eta}\Bigr)\sigma^2\right],
\end{aligned}
\end{equation}
where the last bracket equals $\bigl[1 - \tfrac{\zeta}{\eta}(1-\tfrac{\zeta}{\eta})\bigr]\sigma^2 \le \sigma^2$.
Choosing $\eta, \zeta = \Theta(1/\sqrt{T})$ yields
$\mathbb{E}[L(\bar y_T)] - L^* = O(1/\sqrt{T})$ for an $O(1)$ noise magnitude $\sigma$.
\end{theorem}

\begin{proof}
By \Cref{lem:hb-reduction}, the auxiliary sequence satisfies
$y_{t+1} = y_t - \tilde\eta\,\hat d_t$, where $\hat d_t = \nabla L(y_t) + r_t + \Xi_t$ with
$r_t := d_t - \nabla L_S(y_t)$ the deterministic-gradient inexactness and
\[
  \Xi_t \;:=\; \bigl(1-\tfrac{\zeta}{\eta}\bigr)\xi_t + \tfrac{\zeta}{\eta}\,\xi_{t-1}.
\]

Since $\zeta \le \eta$, $\hat d_t$ is a convex combination of $\hat g_t$ and $\hat g_{t-1}$, hence $\|\hat g_t\| \le G$ a.s.\ implies
$\|\hat d_t\| \le G$ a.s. Following the proof of \Cref{lem:hb-bounds} pathwise with the
stochastic gradients yields the velocity bound
$\|v_t\| \le \eta G/(1-\beta)$ a.s., and consequently
$\|r_t\| \le E_G(\eta,\zeta,\beta)$ a.s.

Note that $\xi_{t-1}$ is $\mathcal{F}_t$-measurable, so
$\mathbb{E}[\Xi_t \mid \mathcal{F}_t] = (\zeta/\eta)\,\xi_{t-1}$ is \emph{not} zero, and
$\Xi_t$ is not a fresh martingale difference. We handle the
non-zero-mean cross term with \Cref{lem:lagged-noise}(3), and the second moment with \Cref{lem:lagged-noise}(1), $\mathbb{E}\|\Xi_t\|^2 \le \sigma_{\mathrm{eff}}^2$.

Expand the squared distance to $w^\star$:
\begin{align*}
  \|y_{t+1} - w^\star\|^2
  &= \|y_t - w^\star\|^2 - 2\tilde\eta\langle\nabla L(y_t), y_t - w^\star\rangle \\
  &\quad
     - 2\tilde\eta\langle r_t + \Xi_t, y_t - w^\star\rangle
     + \tilde\eta^2\|\nabla L(y_t) + r_t + \Xi_t\|^2.
\end{align*}
By convexity, $L(y_t) - L^* \le \langle\nabla L(y_t), y_t - w^\star\rangle$. Rearranging,
\[
  L(y_t) - L^*
  \le \frac{\|y_t - w^\star\|^2 - \|y_{t+1} - w^\star\|^2}{2\tilde\eta}
    - \langle r_t, y_t - w^\star\rangle
    - \langle \Xi_t, y_t - w^\star\rangle
    + \frac{\tilde\eta}{2}\|\nabla L(y_t) + r_t + \Xi_t\|^2.
\]
For the deterministic cross-term, by Cauchy--Schwarz,
\[
  -\mathbb{E}\langle r_t,\, y_t - w^\star\rangle
  \;\le\; \|r_t\|\cdot R
  \;\le\; E_G(\eta,\zeta,\beta)\,R,
\]
and for the noise cross-term, by \Cref{lem:lagged-noise}(3),
\[
  -\mathbb{E}\langle \Xi_t,\, y_t - w^\star\rangle
  \;=\; \tilde\eta\,\frac{\zeta}{\eta}\Bigl(1-\frac{\zeta}{\eta}\Bigr)\mathbb{E}\|\xi_{t-1}\|^2
  \;\le\; \tilde\eta\,\frac{\zeta}{\eta}\Bigl(1-\frac{\zeta}{\eta}\Bigr)\sigma^2 .
\]
For the squared-norm term, using $\|a+b\|^2 \le 2\|a\|^2 + 2\|b\|^2$ and $\|\nabla L(y_t) + r_t\| \le L_1 + E_G(\eta,\zeta,\beta)$ a.s.,
\[
  \frac{\tilde\eta}{2}\,\mathbb{E}\|\nabla L(y_t) + r_t + \Xi_t\|^2
  \;\le\; \tilde\eta\bigl(L_1 + E_G(\eta,\zeta,\beta)\bigr)^2 + \tilde\eta\,\mathbb{E}\|\Xi_t\|^2
  \;\le\; \tilde\eta\bigl(L_1 + E_G(\eta,\zeta,\beta)\bigr)^2 + \tilde\eta\,\sigma_{\mathrm{eff}}^2 ,
\]
using $\mathbb{E}\|\Xi_t\|^2 \le \sigma_{\mathrm{eff}}^2$.
Together, the total noise term per step is
$\tilde\eta\bigl[\sigma_{\mathrm{eff}}^2 + \tfrac{\zeta}{\eta}(1-\tfrac{\zeta}{\eta})\sigma^2\bigr]$.

Taking total expectations of the rearranged inequality, summing from $t = 1$ to $T$, and
telescoping the squared distances:
\begin{align*}
  \sum_{t=1}^T \mathbb{E}[L(y_t) - L^*]
  \le\; &\frac{\|y_1 - w^\star\|^2}{2\tilde\eta}
    + T\cdot R\cdot E_G(\eta,\zeta,\beta)
    + T\tilde\eta\bigl(L_1 + E_G(\eta,\zeta,\beta)\bigr)^2 \\
    &+ T\tilde\eta\left[\sigma_{\mathrm{eff}}^2 + \frac{\zeta}{\eta}\Bigl(1-\frac{\zeta}{\eta}\Bigr)\sigma^2\right].
\end{align*}
Dividing by $T$ and applying Jensen's inequality
$\mathbb{E}[L(\bar y_T)] \le \frac{1}{T}\sum_{t=1}^T \mathbb{E}[L(y_t)]$
yields \eqref{eq:cvx-hb-noisy}. Setting $\eta,\zeta=\Theta(\frac{1}{\sqrt{T}})$, every term on the right-hand side is $O(\frac{1}{\sqrt{T}})$ for $O(1)$ noise magnitude, which gives the stated convergence bound.
\end{proof}

\section{Discrete Sharpness Avoidance and Behavior}

\begin{definition}[Unstable fixed point]\label{def:unstable-fp}
For a dynamical system $G:\mathbb{R}^d\to\mathbb{R}^d$, a point $x\in\mathbb{R}^d$ is an
\emph{unstable fixed point} if $G(x)=x$ and $\max_i |\lambda_i(DG(x))| > 1$.
\cite{hartman1960local} showed that these points are locally unstable, and \cite{panageas2019first} showed that certain such systems converge to unstable fixed points only from a measure-zero set of initializations; we use properties of unstable fixed points of  to establish local convergence properties of SRGD.
\end{definition}

\begin{theorem}[Eigenvalue Geometry of the Linearized Iteration]\label{thm:eigval-geometry}
Let $w^\star$ be a stationary point of $L_S$ s.t. $\nabla L_S(w^\star) = 0$ and consider
the linearization of \ref{alg:cc_momentum} around $w^\star$ on the lifted ``double'' state
$z_t := (w_{t+1}, w_t) \in \mathbb{R}^{2d}$. The linearized iteration matrix is:
\[
  T(w^\star) \;:=\;
  \begin{bmatrix}
    (1+\beta)I_d - (\eta-\zeta)\nabla^2 L_S(w^\star) & -\bigl(\beta I_d + \zeta\nabla^2 L_S(w^\star)\bigr) \\[2pt]
    I_d & 0
  \end{bmatrix}
\]
Is block-diagonalizable by the eigenbasis of $\nabla^2 L_S(w^\star)$, such that the following matrix has the same characteristic polynomial as the following matrices chained diagonally:
\[
  T_\lambda \;=\; \begin{bmatrix} 1 + \beta - (\eta-\zeta)\lambda & -(\beta + \zeta\lambda) \\ 1 & 0 \end{bmatrix},
  \qquad \lambda \in \sigma(\nabla^2 L_S(w^\star)),
\]
Such that the characteristic polynomial is the multiplication of all $p_\lambda(r) := |r\cdot I-T_\lambda| = r^2 - a(\lambda)r + q(\lambda)$, where
\[
  a(\lambda) := 1 + \beta - (\eta-\zeta)\lambda, \qquad
  q(\lambda) := \beta + \zeta\lambda.
\]
By Vieta's formulas, the eigenvalues $r_\pm(\lambda)$ of $T_\lambda$ satisfy
$r_+(\lambda)\,r_-(\lambda) = q(\lambda)$ and $r_+(\lambda) + r_-(\lambda) = a(\lambda)$.
Let $\Delta(\lambda) := a(\lambda)^2 - 4q(\lambda)$ mark the discriminant. Then:

\begin{enumerate}
  \item The eigenvalues of $T_\lambda$ are a complex pair iff
        $\Delta(\lambda) < 0$, and real iff $\Delta(\lambda) \ge 0$.
  \item  If $\Delta(\lambda) < 0$, then
        $r_\pm(\lambda) = \sqrt{q(\lambda)}\,e^{\pm i \theta(\lambda)}$ with
        \[
          |r_\pm(\lambda)| \;=\; \sqrt{\beta + \zeta\lambda},
          \qquad
          \cos\theta(\lambda) \;=\; \frac{1+\beta-(\eta-\zeta)\lambda}{2\sqrt{\beta+\zeta\lambda}}.
        \]
        Specifically: $|r_\pm(\lambda)| < 1 \iff \beta + \zeta\lambda < 1$.
  \item  If $\Delta(\lambda) \ge 0$, then $r_\pm(\lambda) \in \mathbb{R}$
        and:
        \begin{itemize}
          \item if $q(\lambda) > 0$, the roots have the same sign, namely the sign of
                $a(\lambda)$ (both positive when $a(\lambda) > 0$; both negative when $a(\lambda) < 0$);
          \item if $q(\lambda) < 0$, the roots have opposite signs;
          \item if $q(\lambda) = 0$, one root is $0$ and the other equals $a(\lambda)$.
        \end{itemize}
  \item If $\Delta(\lambda) \ge 0$, the
        polynomial values $p_\lambda(1) = \eta\lambda$ and $p_\lambda(-1) = 2(1+\beta) - (\eta - 2\zeta)\lambda$
        determine root location as follows. Since $p_\lambda$ is an upward-opening parabola
        with vertex at $a(\lambda)/2$:
        \begin{itemize}
          \item \emph{$p_\lambda(1) < 0$}: $1$ lies strictly between the roots, so
                $r_-(\lambda) < 1 < r_+(\lambda)$.
          \item \emph{$p_\lambda(1) > 0$}: both roots lie strictly on the same side of $1$,
                with both $> 1$ iff $a(\lambda) > 2$ and both $< 1$ iff $a(\lambda) < 2$.
          \item \emph{$p_\lambda(1) = 0$}: $1$ is a root.
        \end{itemize}
        The analogous statements hold for $-1$ with $a(\lambda)$ replaced by $-a(\lambda)$
        in the threshold (i.e., both roots $< -1$ iff $a(\lambda) < -2$).
  \item The eigenvalues of $T_\lambda$
        satisfy $|r_\pm(\lambda)| < 1$ iff
        \begin{equation}\label{eq:schur-conditions}
          \beta + \zeta\lambda < 1, \qquad
          \eta\lambda > 0, \qquad
          2(1+\beta) - (\eta - 2\zeta)\lambda > 0.
        \end{equation}
\end{enumerate}
\end{theorem}

\begin{proof}
For a quadratic $p(r) = r^2 - a r + q$ with roots $r_\pm$, the quadratic formula gives
\[
  r_\pm \;=\; \frac{a \pm \sqrt{a^2 - 4q}}{2},
\]
and Vieta's formulas give
\[
  r_+ + r_- \;=\; a, \qquad r_+\, r_- \;=\; q.
\]

\medskip
\noindent\emph{Item (1).} The discriminant of $p_\lambda$ is $\Delta(\lambda) = a(\lambda)^2 - 4q(\lambda)$;
the roots are real iff $\Delta(\lambda) \ge 0$ and a complex conjugate pair iff $\Delta(\lambda) < 0$.

\medskip
\noindent\emph{Item (2).} If $\Delta(\lambda) < 0$, write
$r_\pm(\lambda) = \tfrac{1}{2}\bigl(a(\lambda) \pm i\sqrt{-\Delta(\lambda)}\bigr)$.
By Vieta, $|r_\pm(\lambda)|^2 = r_+(\lambda)\, r_-(\lambda) = q(\lambda) = \beta + \zeta\lambda$,
so $|r_\pm(\lambda)| = \sqrt{\beta + \zeta\lambda}$. The real part is
$\mathrm{Re}(r_\pm) = a(\lambda)/2$, as such
\[
  \cos\theta(\lambda) \;=\; \frac{\mathrm{Re}(r_\pm)}{|r_\pm|}
                        \;=\; \frac{a(\lambda)}{2\sqrt{q(\lambda)}}
                        \;=\; \frac{1+\beta-(\eta-\zeta)\lambda}{2\sqrt{\beta+\zeta\lambda}}.
\]
Such that: $|r_\pm(\lambda)| < 1 \iff q(\lambda) < 1 \iff \beta + \zeta\lambda < 1$.

\medskip
\noindent\emph{Item (3).} If $\Delta(\lambda) \ge 0$, the eigenvalues are real and given
explicitly by the quadratic formula:
\[
  r_\pm(\lambda) \;=\; \frac{a(\lambda) \;\pm\; \sqrt{\Delta(\lambda)}}{2}.
\]
By Vieta, $r_+ r_- = q(\lambda)$, so $q(\lambda) > 0$ forces the roots to share a common
sign, while $q(\lambda) < 0$ forces opposite signs. When $q(\lambda) > 0$, the common sign is
that of $r_+ + r_- = a(\lambda)$: indeed, if both roots were positive their sum would be
positive, and if both negative their sum would be negative. The case $q(\lambda) = 0$
gives $r_+ r_- = 0$, so one root is zero; the other is $a(\lambda)$ from Vieta.

\medskip
\noindent\emph{Item (4).} Since $p_\lambda$ is an upward-opening monic quadratic, its values
$p_\lambda(\pm 1)$ encode where the point $\pm 1$ sits relative to the closed interval
$[r_-(\lambda), r_+(\lambda)]$ between the roots:
\begin{itemize}
  \item $p_\lambda(c) < 0$ iff $c$ lies strictly between the two roots
        (i.e., $r_- < c < r_+$).
  \item $p_\lambda(c) > 0$ iff $c$ lies strictly outside the closed root interval
        (i.e., $c < r_-$ or $r_+ < c$).
  \item $p_\lambda(c) = 0$ iff $c$ is a root.
\end{itemize}
When $p_\lambda(1) > 0$ (so $1$ is outside the root interval), distinguishing whether both
roots are $> 1$ or both are $< 1$ requires the vertex $a(\lambda)/2$: if $a(\lambda)/2 > 1$
the interval lies to the right of $1$; if $a(\lambda)/2 < 1$ it lies to the left. Computing
$p_\lambda(1) = 1 - a(\lambda) + q(\lambda) = \eta\lambda$ and
$p_\lambda(-1) = 1 + a(\lambda) + q(\lambda) = 2(1+\beta) - (\eta-2\zeta)\lambda$ gives the
expressions in the theorem statement. The analogous statement at $-1$ uses $-a(\lambda)/2$
as the criterion (both roots $< -1$ iff $a(\lambda) < -2$).

\medskip
\noindent\emph{Item (5).} The Schur--Cohn criterion for a real monic quadratic states that
both roots lie strictly inside the unit disk iff $|q| < 1$, $p(1) > 0$, and $p(-1) > 0$.
Substituting $a(\lambda)$ and $q(\lambda)$ yields exactly the three inequalities
\eqref{eq:schur-conditions}. The lower bound $\beta + \zeta\lambda > -1$ is automatic in
the parameter regime of interest, since $\beta \in [0,1)$, $\zeta \ge 0$, and $\eta\lambda > 0$.
\end{proof}

\begin{corollary}[Discrete Iterates Sharpness Convergence and Stable Updates - Formal]\label{cor:stability}
Run \ref{alg:cc_momentum} with $\eta > 0$, $\zeta \ge 0$, and $\beta \in [0,1)$, and suppose its
iterates remain bounded. Let $w^\star$ be a stationary accumulation point of $\{w_t\}$.

\medskip
\noindent\emph{Local linear convergence.} The iteration converges locally and linearly to
$w^\star$ if every eigenvalue of $T(w^\star)$ lies strictly inside the unit disk, equivalently,
if for every $\lambda \in \sigma(\nabla^2 L_S(w^\star))$ the conditions
\eqref{eq:schur-conditions} hold. This forces $w^\star$ to be a non-degenerate local minimum
with Hessian spectrum bounded above:
\[
  \lambda_{\min}(\nabla^2 L_S(w^\star)) > 0
  \quad \text{and} \quad
  \lambda_{\max}(\nabla^2 L_S(w^\star)) < b_{\mathrm{hb}}(\eta, \zeta, \beta),
\]
where
\[
  b_{\mathrm{hb}}(\eta, \zeta, \beta) =
  \begin{cases}
    \min\!\left\{\dfrac{1-\beta}{ \zeta},\, \dfrac{2(1+\beta)}{\eta-2\zeta}\right\},
      & 0 \le \frac{\zeta}{\eta} < \tfrac{1}{2}, \\[8pt]
    \dfrac{1-\beta}{\zeta}, & \frac{\zeta}{\eta} \ge \tfrac{1}{2}.
  \end{cases}
\]

If some eigenvalue of $T(w^\star)$ lies outside the closed unit disk, the linearization is
unstable and iterates generically escape a neighborhood of $w^\star$. By
\Cref{thm:eigval-geometry}, the geometry of the escape along the offending eigen-direction
$\lambda$ falls into one of three exclusive modes:
\begin{enumerate}
  \item \textbf{Monotonic Divergence} ($\Delta(\lambda) \ge 0$, real roots, with at least
        one strictly greater than $1$ and neither at most $-1$). Iterates grow monotonically
        along this direction without sign flipping or rotation. This mode arises in two
        sub-regimes:
        \begin{itemize}
          \item \emph{Negative-curvature (saddle/concave) escape:} $\lambda < 0$. One real root
                exceeds $+1$ while its companion lies in $(-1, 1)$. The growth is
                $u_t \sim r_+(\lambda)^t u_0$ along the negative-curvature direction.
          \item \emph{Positive-curvature overshoot} (only when $\zeta > \eta$): there exists
                $\lambda > 0$ at which both real roots exceed $+1$, namely the regime
                $\lambda > (1-\beta)/\zeta$ with $\Delta(\lambda) \ge 0$ and
                $a(\lambda) > 2$. Both roots contribute monotonic growth simultaneously.
        \end{itemize}
  \item \textbf{Rotational Divergence} ($\Delta(\lambda) < 0$ and $\beta + \zeta\lambda \ge 1$):
        a complex conjugate pair leaves the unit circle outward at angle $\theta(\lambda)$.
        Iterates spiral outward with growth factor $\sqrt{\beta+\zeta\lambda}$ per step,
        completing one orbit every $2\pi/\theta(\lambda)$ steps (Neimark--Sacker geometry).
        This mode requires $\zeta > 0$.
  \item \textbf{Oscillatory Divergence} ($\Delta(\lambda) \ge 0$ and $2(1+\beta) - (\eta-2\zeta)\lambda \le 0$):
        a real eigenvalue is at most $-1$. Iterates grow with sign-flipping around the
        stationary point at every step. This mode is suppressed when $\zeta/\eta \ge 1/2$,
        in which case the third Schur condition holds automatically for all $\lambda > 0$.
\end{enumerate}
\end{corollary}

\begin{proof}
By Hartman--Grobman \cite{hartman1960local} applied to the sequence
$\widetilde z_{t+1} = T(w^\star)\widetilde z_t + O(\|\widetilde z_t\|^2)$ (where
$\widetilde z_t = (e_{t+1}^\top, e_t^\top)^\top$ with $e_t = w_t - w^\star$), local
asymptotic stability of $w^\star$ is equivalent to Schur stability $\rho(T(w^\star)) < 1$,
which by \Cref{thm:eigval-geometry}, we know (5) reduces to \eqref{eq:schur-conditions} holds
for every Hessian eigenvalue.

The threshold $b_{\mathrm{hb}}$ is the binding intersection of the upper-curvature
conditions $\beta + \zeta\lambda < 1$ and $2(1+\beta) - (\eta-2\zeta)\lambda > 0$ over
$\lambda > 0$:
\begin{itemize}
  \item When $\eta - 2\zeta > 0$ (i.e., $\zeta/\eta < 1/2$), both conditions are upper
        bounds on $\lambda$; the tighter is the minimum of $(1-\beta)/\zeta$ and
        $2(1+\beta)/(\eta-2\zeta)$.
  \item When $\eta - 2\zeta = 0$, the second condition becomes $2(1+\beta) > 0$, vacuous.
  \item When $\eta - 2\zeta < 0$ (i.e., $\zeta/\eta > 1/2$), the second condition rearranges
        to $\lambda > 2(1+\beta)/(\eta-2\zeta)$, automatic since the right-hand side is
        negative and $\lambda > 0$.
\end{itemize}
In the latter two cases only the first condition $(1-\beta)/\zeta$ is binding, giving the
case split.

The classification of divergence modes is read from \Cref{thm:eigval-geometry} as distinct
ways the eigenvalues of $T_\lambda$ can exit the unit disk. The three failure modes
correspond exactly to violations of the three Schur conditions \eqref{eq:schur-conditions}:
\begin{itemize}
  \item \emph{Mode (3)} corresponds to the failure of the third Schur condition,
        $2(1+\beta) - (\eta-2\zeta)\lambda \le 0$, equivalently $p_\lambda(-1) \le 0$. By
        \Cref{thm:eigval-geometry} item (4), $p_\lambda(-1) \le 0$ implies that $-1$ lies
        between the roots, so $r_-(\lambda) \le -1$. By the case-split analysis above,
        this is impossible when $\zeta/\eta \ge 1/2$.
  \item \emph{Mode (2)} corresponds to violation of the first Schur condition
        $q(\lambda) < 1$ in the complex regime $\Delta(\lambda) < 0$. By
        \Cref{thm:eigval-geometry} item (2), $|r_\pm(\lambda)| = \sqrt{q(\lambda)} \ge 1$
        with rotation angle $\theta(\lambda)$ satisfying
        $\cos\theta(\lambda) = a(\lambda)/(2\sqrt{q(\lambda)})$.
  \item \emph{Mode (1)} covers the remaining failure: real roots ($\Delta(\lambda) \ge 0$)
        with at least one of magnitude $> 1$ and none $\le -1$, i.e., a violation of the
        first or second Schur condition while the third holds. This decomposes further:
        \begin{itemize}
          \item \emph{Saddle/concave case:} the second Schur condition $\eta\lambda > 0$
                fails, so $\lambda < 0$ and $p_\lambda(1) = \eta\lambda < 0$. By
                \Cref{thm:eigval-geometry} item (4), $p_\lambda(1) < 0$ places $1$ strictly
                between the real roots, so $r_+(\lambda) > 1$ and $r_-(\lambda) < 1$. For
                $|\lambda|$ small, $|q(\lambda)| < 1$ and the third Schur condition holds,
                ensuring $r_-(\lambda) > -1$.
          \item \emph{Positive-curvature case:} the first Schur condition fails,
                $q(\lambda) = \beta + \zeta\lambda \ge 1$, with $\Delta(\lambda) \ge 0$ and
                the third Schur condition $p_\lambda(-1) > 0$ still holding. By
                \Cref{thm:eigval-geometry} item (4), $p_\lambda(-1) > 0$ rules out a root
                $\le -1$. Since $q(\lambda) > 0$, by item (3) the real roots share sign;
                their common sign is that of $a(\lambda)$, which by the third Schur
                condition cannot be such that both roots are $\le -1$, so both roots are
                positive. Since the roots are real, positive, and have product
                $q(\lambda) \ge 1$, the AM--GM inequality gives
                $a(\lambda) = r_+ + r_- \ge 2\sqrt{r_+ r_-} = 2\sqrt{q(\lambda)} \ge 2$,
                so by item (4) again both roots exceed $1$. The condition $a(\lambda) \ge 2$
                rearranges to $(\zeta - \eta)\lambda \ge 1 - \beta$ for $\lambda > 0$,
                which has solutions only when $\zeta > \eta$; hence this regime is non-empty
                exactly when $\zeta > \eta$.
        \end{itemize}
\end{itemize}
\end{proof}

\begin{corollary}[No Oscillatory Divergence when $\zeta \geq \eta/2$]\label{cor:no-oscillation}
If $\zeta \geq \eta/2$, then for every $\lambda > 0$ the third Schur condition
$2(1+\beta) - (\eta-2\zeta)\lambda > 0$ holds automatically, and Oscillatory Divergence
(\Cref{cor:stability}, mode 3) cannot occur.
\end{corollary}

\begin{proof}
For $\zeta \geq \eta/2$, $\eta - 2\zeta \leq 0$, so $-(\eta-2\zeta)\lambda \geq 0$ for $\lambda > 0$,
giving $2(1+\beta) - (\eta-2\zeta)\lambda \geq 2(1+\beta) > 0$.
\end{proof}

\section{Continuous Stability}

\begin{definition}[Ordinary Differential Equation]
An ODE of order $n$ is an equation of the form
\[
x^{(n)}=F\!\left(t,\, x,\, x',\, x'',\, \ldots,\, x^{(n-1)}\right),
\]
Where  $x = x(t)$ is a function of $t$, and $x^{(k)}$ denotes its $k$-th derivative with respect to $t$.
\end{definition}

\begin{definition}[Local Lyapunov Stability]
Let $f : \mathbb{R}^n \to \mathbb{R}^n$ and consider the autonomous continuous-time dynamical system
$$
    \dot{x}(t) = f(x(t)), \quad t \in \mathbb{R}_{\geq 0},
$$
with equilibrium point $x^* \in \mathbb{R}^n$, i.e.\ $f(x^*) = 0$.

The equilibrium $x^*$ is said to be \emph{locally Lyapunov stable} if for every
$\varepsilon > 0$ there exists $\delta = \delta(\varepsilon) > 0$ such that
$$
    \|x(0) - x^*\| < \delta
    \;\Longrightarrow\;
    \|x(t) - x^*\| < \varepsilon \quad \forall\, t \geq 0.
$$

Suppose $f$ is continuously differentiable in a neighborhood of $x^*$, and let $J = Df(x^*) \in \mathbb{R}^{n \times n}$ denote
the Jacobian of $f$ at $x^*$. Then:
\begin{itemize}
    \item If all eigenvalues $\lambda_i$ of $J$ satisfy $\operatorname{Re}(\lambda_i) < 0$,
          then $x^*$ is locally \emph{asymptotically} stable (hence also Lyapunov stable).
    \item If all eigenvalues satisfy $\operatorname{Re}(\lambda_i) \leq 0$ and every
          eigenvalue with $\operatorname{Re}(\lambda_i) = 0$ is \emph{semisimple}
          (i.e.\ its algebraic and geometric multiplicities coincide), then $x^*$
          is Lyapunov stable.
    \item If at least one eigenvalue satisfies $\operatorname{Re}(\lambda_i) > 0$,
          then $x^*$ is unstable.
\end{itemize}

\end{definition}

\begin{theorem}[Continuous Sharpness Avoidance -- Formal]\label{thm:ode-formal}
For any $L_S$ empirical loss function and any \emph{non-degenerate} local minimum $w^\star$ of $L_S$ (i.e.\ $\nabla^2 L_S(w^\star) \succ 0$), the ODE \ref{eq:pde} is locally \emph{asymptotically} stable at $w^\star$ iff $w^\star$ is a $\frac{\gamma}{\delta}$-wide minimum of $L_S$, i.e.,
\[
  \lambda_{\max}(\nabla^2 L_S(w^\star)) < \frac{\gamma}{\delta}.
\]
When $\delta = 0$, i.e., regular heavy-ball momentum GD, the ODE is locally asymptotically stable at every non-degenerate local minimum, no matter how sharp $w^\star$ is. 
\end{theorem}
\begin{proof}
Since $w^\star$ is a local minimum, $\nabla L_S(w^\star) = 0$ and $\nabla^2 L_S(w^\star) \succeq 0$. We assume the strict case $\nabla^2 L_S(w^\star) \succ 0$ (non-degenerate minimum), so all eigenvalues $\lambda$ of $\nabla^2 L_S(w^\star)$ are strictly positive.
Reformulating ODE \ref{eq:pde} as an autonomous dynamical system on $(w, \dot{w})$:
\[
\frac{d}{dt}(w, \dot{w}) = F(w, \dot{w}) := \bigl(\dot{w},\; (\delta \nabla^2 L_S(w) - \gamma I)\dot{w} - \xi \nabla L_S(w)\bigr).
\]
The Jacobian of the field is
\begin{equation}
J_F(w, \dot{w}) =
    \begin{bmatrix} 0 & I \\ \delta\, D_w[\nabla^2 L_S(w)\dot{w}] - \xi \nabla^2 L_S(w) & \delta \nabla^2 L_S(w) - \gamma I \end{bmatrix},
\end{equation}
where $D_w[\nabla^2 L_S(w)\dot{w}]$ denotes the derivative with respect to $w$ of the linear-in-$\dot{w}$ term. At the stationary (zero-velocity) point $(w^\star, 0)$, this term vanishes since $\dot{w} = 0$, giving:
\begin{equation}
J_F(w^\star, 0) =
    \begin{bmatrix} 0 & I \\ -\xi \nabla^2 L_S(w^\star) & \delta \nabla^2 L_S(w^\star) - \gamma I \end{bmatrix}.
\end{equation}
The jacobian block-diagnolizable by the eigenbasis of  $\nabla^2 L_S(w^\star)$, such that the following matrix has the same characteristic polynomial as the following matrices chained diagonally:
\[
\; \begin{bmatrix}0  & I \\- \xi\cdot\lambda & \delta\cdot\lambda-\gamma\end{bmatrix},
  \qquad \lambda \in \sigma(\nabla^2 L_S(w^\star)),
\]
With characteristic polynomial:
\[
= \prod_{i \in [d]} \Bigl(r^2 + r\bigl(\gamma - \delta \lambda_i(\nabla^2 L_S(w^\star))\bigr) + \xi \lambda_i(\nabla^2 L_S(w^\star))\Bigr).
\]
By the quadratic formula, the eigenvalues of the Jacobian are, for each eigenvalue $\lambda > 0$ of $\nabla^2 L_S(w^\star)$:
\begin{equation}
 r_\pm(\lambda) = \frac{(\delta \lambda - \gamma) \pm \sqrt{(\delta \lambda - \gamma)^2 - 4\xi \lambda}}{2}.
\end{equation}
Local asymptotic stability requires every such eigenvalue to have strictly negative real part. We'll split to cases:

\textbf{Case 1: $(\delta\lambda - \gamma)^2 - 4\xi\lambda < 0$.}

The roots are complex conjugates with real part $\frac{\delta\lambda - \gamma}{2}$, which is strictly negative iff $\delta \lambda < \gamma$.

\textbf{Case 2: $(\delta\lambda - \gamma)^2 - 4\xi\lambda \ge 0$.}

The roots are real. Since $\eta\lambda > 0$, both roots have the same sign, and that sign is determined by $\delta\lambda - \gamma$: both negative iff $\delta\lambda < \gamma$.
In both cases, $\mathrm{Re}(r_\pm(\lambda)) < 0$ iff $\delta \lambda < \gamma$, i.e., $\lambda < \frac{\gamma}{\delta}$.
For local asymptotic stability of $(w^\star, 0)$, this must hold for every eigenvalue of $\nabla^2 L_S(w^\star)$, which is equivalent to
\[
\lambda_{\max}(\nabla^2 L_S(w^\star)) < \frac{\gamma}{\delta}.
\]
When $\delta = 0$, the condition reduces to $0 < \gamma$, which holds by assumption regardless of $\lambda_{\max}$, as such, heavy-ball momentum GD is locally stable around any non-degenerate local minimum.
\end{proof}

\end{document}